\documentclass{article}
\usepackage{leaplab}
\usepackage[T1]{fontenc}
\usepackage{lmodern}
\usepackage{tcolorbox}
\usepackage{xurl}
\setcitestyle{authoryear,round,citesep={;},aysep={,},yysep={;}}
\usepackage{amsmath,amssymb}
\usepackage{graphicx}
\usepackage{booktabs}
\usepackage{multirow}
\usepackage{array}
\usepackage{tabularx}
\usepackage{float}
\usepackage{xcolor}
\usepackage{microtype}
\usepackage{url}
\usepackage{hyperref}
\hypersetup{colorlinks=true,linkcolor=[rgb]{0.45,0.19,0.42},citecolor=[rgb]{0,0.31,0.54},urlcolor=[rgb]{0,0.31,0.54},pdftitle={AdaRelate: Learning to Acquire Multiscale Evidence for EEG Emotion Recognition},pdfauthor={Qilin Li, Bianna Chen, Zelin Song, Yulin Wang, Gao Huang}}
\let\cite\citep


\definecolor{AdaLavender}{HTML}{A191D9}
\definecolor{AdaDeep}{HTML}{55416F}
\definecolor{AdaLight}{HTML}{F2F2F2}
\newcommand{\pp}{\,\mathrm{pp}}
\newcommand{\method}{AdaRelate}
\newcommand{\R}{\mathbb{R}}

\newcommand{\paperdate}{December 17, 2026}
\newcommand{\papertitle}{AdaRelate: Learning to Acquire Multiscale Evidence for EEG Emotion Recognition}
\newcommand{\paperauthors}{Qilin Li$^{1}$, \ Bianna Chen$^{2}$, \ Zelin Song$^{1}$, \ Yulin Wang$^{1,\ast}$, \ Gao Huang$^{1,\ast}$}
\fancypagestyle{fancytitlepage}{
  \fancyhf{}
  \lhead{\includegraphics[height=1.5cm]{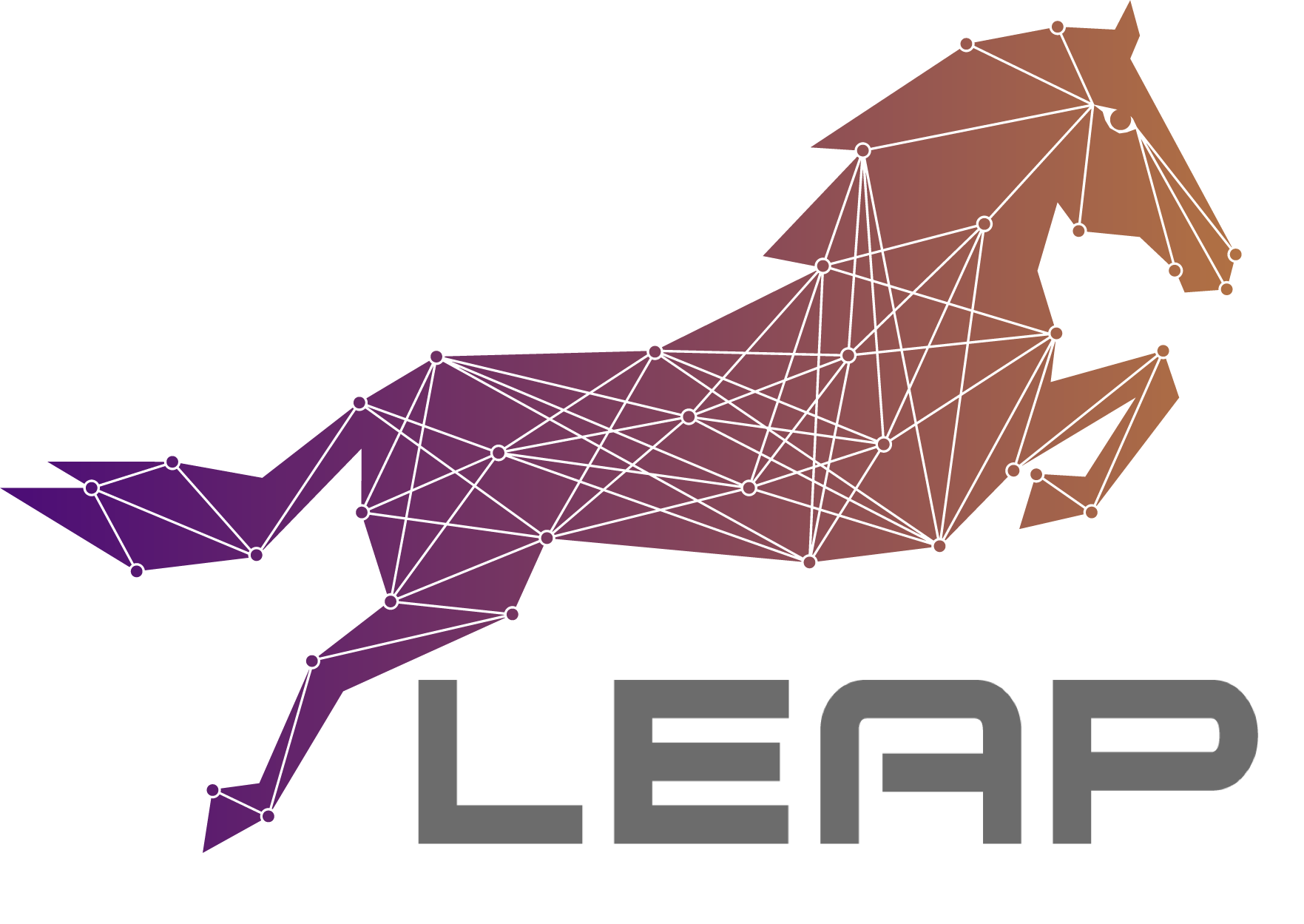}}
  \rhead{\itshape\paperdate}
}
\begin{document}
\raggedbottom
\setlength{\headheight}{47pt}
\setlength{\headsep}{-27pt}
\AddToHookNext{shipout/after}{\global\headheight=12pt\global\headsep=8pt}
\icmltitlerunning{AdaRelate}
\icmltitle{\texorpdfstring{AdaRelate: Learning to Acquire Multiscale Evidence\\[2pt]for EEG Emotion Recognition}{\papertitle}}
\noindent{\bfseries\paperauthors}\par
\smallskip
\noindent{\small $^{1}$Department of Automation, Tsinghua University\\
$^{2}$School of Computer and Artificial Intelligence, Nanjing University of Finance and Economics}\par
\smallskip
\noindent{\small \href{mailto:qilinli@ieee.org}{\texttt{qilinli@ieee.org}}\quad \href{mailto:biannachen123@gmail.com}{\texttt{biannachen123@gmail.com}}\quad \href{mailto:qianchen826@gmail.com}{\texttt{qianchen826@gmail.com}}\\\href{mailto:yulin-wang@tsinghua.edu.cn}{\texttt{yulin-wang@tsinghua.edu.cn}}\quad \href{mailto:gaohuang@tsinghua.edu.cn}{\texttt{gaohuang@tsinghua.edu.cn}}\quad $^{\ast}$Corresponding authors}\par
\smallskip
\noindent{\small\itshape Accepted at ICLR 2027\quad\textbar\quad
\href{https://github.com/QilinLi147/AdaRelate}{\textnormal{\texttt{github.com/QilinLi147/AdaRelate}}}}\par
\begin{tcolorbox}[colback=black!5,colframe=white,boxrule=0pt,arc=10pt,left=16pt,right=16pt,top=12pt,bottom=12pt,before skip=10pt,after skip=10pt]
Emotion-related EEG structure spans individual channels, geometry-defined regions, and relations between regions, yet the useful scale and target change with each recording. Existing static and sample-adaptive graphs generally instantiate a broad relational representation in one pass, before the value of its constituent computations is known. \method{} instead formulates recognition as reliability-anchored sequential hierarchical evidence acquisition. A training-fitted low-order anchor supplies initial class logits. A graph-constrained actor--critic then selects a REGION, CHANNEL, RELATION, or STOP action; only the selected shared expert is evaluated, and its evidence conditions the next decision. A strictly forward accumulator incorporates preceding windows within each trial. {Matched single-window comparisons favour AdaRelate over instance-adaptive graphs on four datasets. At six expert calls, three-seed comparisons give gains of 0.54--0.71 percentage points over the strongest alternative router without history.} {On MPED,} a matched three-seed evaluation yields 66.81\% Accuracy, against 65.87\% for one-shot top-$k$, 65.64\% for no-RL routing, and {65.42\% for legal random}. {The original MPED component analysis attributes} 7.42 points to the anchor and 6.06 points to forward history. Evidence-nulling diagnostics show that acquired evidence changes subsequent actions and stopping decisions, and four-dataset maps reveal distinct channel, region, and relation allocations. {Call-matched stopping controls and held-out-session evaluation further support adaptive evidence acquisition. The results support a hierarchical EEG interface that combines a reliable prediction base with sample-conditioned computation.}
\end{tcolorbox}

\section{Introduction}

Emotion recognition from EEG is intrinsically hierarchical. An electrode records local activity, groups of electrodes describe broader spatial patterns, and interactions between groups provide relational evidence that cannot be reduced to either endpoint alone. The informative level is not fixed: discriminative channels and spatial organisation vary between individuals and across sessions, trials, and local signal conditions \citep{zheng2015seed,song2019mped,song2020iag}. A useful model must therefore represent channel, region, and inter-region evidence while adapting the computation path to the current sample.

\begin{figure}[t]
  \centering
  \includegraphics[width=0.90\linewidth]{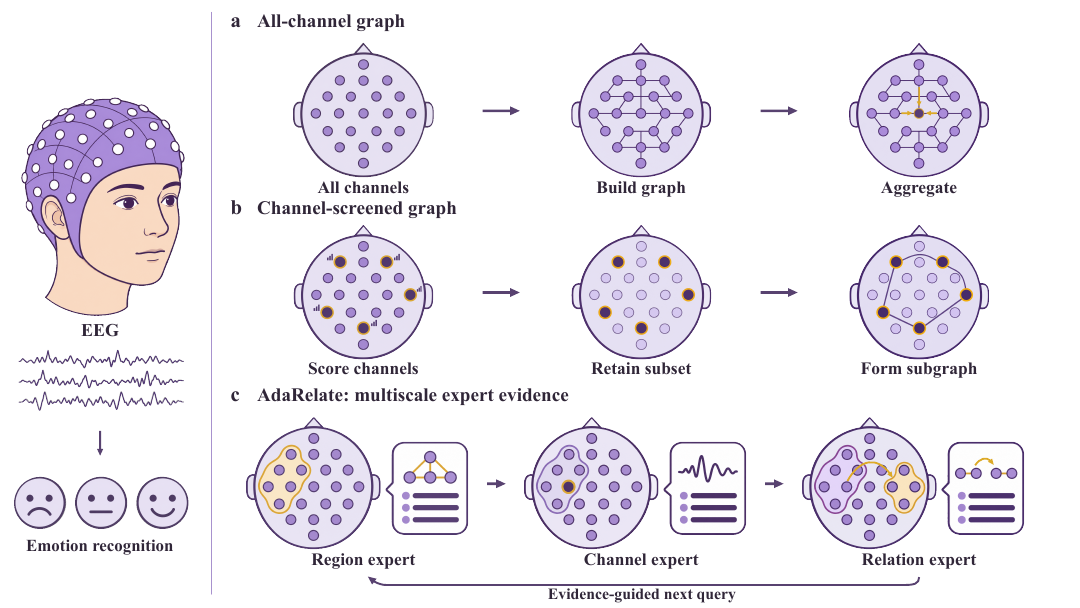}
  \caption{Three EEG graph-inference strategies. (a) All channels are retained for graph construction and message aggregation. (b) Channel screening precedes construction of a selected-channel subgraph. (c) \method{} queries REGION, CHANNEL, and inter-region RELATION experts, with acquired evidence conditioning the next query. The shared EEG-to-emotion task is shown on the left. Sensor positions and groups are schematic.}
  \label{fig:problem}
\end{figure}

Graph neural networks offer a natural representation, ranging from shared adjacency learning to instance-adaptive, temporal, frequency-aware, and multiscale graphs \citep{song2020dgcnn,song2020iag,li2024atgrnet,li2025freqdgt,zhou2025dtcgcn,liu2025msgm}. {The distinction addressed here concerns execution. In the graph architectures considered, sample-dependent connections determine message aggregation, whereas the present policy selects separately executable evidence operations. Each acquired item can affect the next target and the stopping decision.} Figure~\ref{fig:problem} contrasts this one-shot execution pattern with the proposed sequential alternative.

\method{} addresses two connected problems. On the EEG side, it makes the spatial hierarchy explicit: REGION actions open coarse geometry groups, CHANNEL actions acquire electrode-specific temporal--spectral evidence within an opened region, and RELATION actions compare two opened regions. The resulting path links local signals, regional summaries, and inter-region interactions to the evolving emotion logits. On the methodological side, graph computation becomes a constrained sequential decision process. A low-order reliability anchor supplies a stable starting prediction; a single actor--critic selects the next legal target; only the chosen shared expert runs; and STOP terminates acquisition when further evidence is not selected.

The acquired item updates both the recurrent state and a bounded class-logit residual, allowing later choices to respond to earlier evidence. Trial chronology provides a complementary source: the output accumulator resets at each trial and combines current and preceding windows only. This strictly forward rule exploits affective continuity while preserving the direction of information flow.

The contributions follow these two axes. First, a typed REGION--CHANNEL--RELATION grammar represents EEG evidence at three coupled spatial scales and yields an inspectable path to the emotion prediction. Second, reliability-anchored actor--critic routing resolves which legal computation to execute next and when to stop, rather than fixing the graph before evidence acquisition. Third, four-dataset recognition results are accompanied by matched routing controls, feedback-sensitive RL diagnostics, learned-stopping measurements, and channel--region--relation visualisations. The resulting evidence links recognition gains to the behaviour of the proposed decision process.

\begin{figure}[t]
  \centering
  \includegraphics[width=\linewidth]{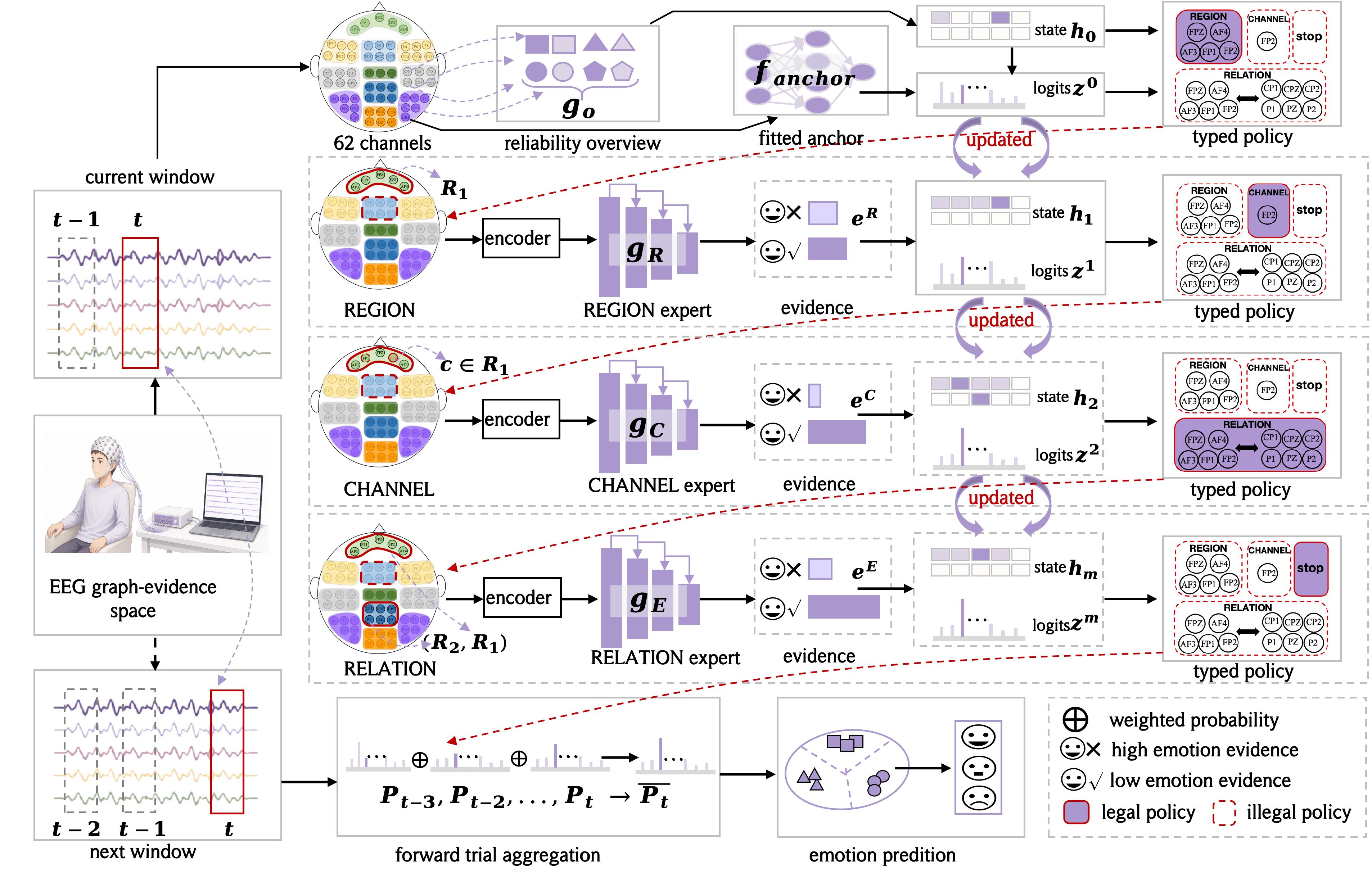}
  \caption{Detailed \method{} framework. A reliability overview and fitted anchor initialise the state and zero-action logits. At each step, the actor--critic selects one legal REGION, CHANNEL, RELATION, or STOP target. The selected expert alone returns evidence for the bounded state and logit update; after stopping, the output integrates current and preceding windows within the trial.}
  \label{fig:framework}
\end{figure}

\section{Method}

\subsection{Sequential hierarchical acquisition}

Let $\mathbf X_n\in\R^{C\times T\times B}$ denote an EEG sample with $C=62$ channels, $T=10$ temporal positions, and $B=5$ frequency bands; $y_n$ is its emotion label. Deterministic sensor geometry partitions the channels into eight regions and induces 28 unordered region pairs. At acquisition step $j$, let $\mathcal O_j$, $\mathcal Q_j$, and $\mathcal P_j$ contain the opened regions, queried channels, and queried region pairs. The legal set is
\begin{equation}
\begin{aligned}
\mathcal L_j={}&\{R_r:r\notin\mathcal O_j\}
\cup\{C_c:\rho(c)\in\mathcal O_j,\ c\notin\mathcal Q_j\}\\
&\cup\{E_{rs}:r,s\in\mathcal O_j,\ (r,s)\notin\mathcal P_j\}
\cup\{S:j\ge K_{\min}\},
\end{aligned}
\label{eq:legalset}
\end{equation}
where $R_r$, $C_c$, $E_{rs}$, and $S$ denote REGION, CHANNEL, RELATION, and STOP actions; $\rho(c)$ returns the region of channel $c$, and $K_{\min}$ is the first stopping step. A channel is therefore queried only after its region is available, and a relation requires both endpoint regions. {The hierarchy in \eqref{eq:legalset} is an executable dependency structure rather than a post-hoc grouping.}

The actor--critic scores only $\mathcal L_j$. A selected action invokes one shared expert and updates the acquisition state and class logits:
\begin{equation}
 a_j\sim P_\theta(\cdot\mid\mathbf h_{j-1},\mathcal L_j),\qquad
 \mathbf e_j=E_{a_j}(\mathbf X_n),\qquad
 (\mathbf h_j,\mathbf z_n^{(j)})=F(\mathbf h_{j-1},\mathbf z_n^{(j-1)},\mathbf e_j).
\label{eq:sequential}
\end{equation}
Here $P_\theta$ is the policy, $E_{a_j}$ is the expert chosen by $a_j$, and $F$ is the recurrent state--logit transition. {The vectors $\mathbf h_j$, $\mathbf e_j$, and $\mathbf z_n^{(j)}$ denote the recurrent state, acquired evidence, and class logits, respectively. Equation~\eqref{eq:sequential} applies to evidence actions; STOP terminates the path without an expert call.} Training samples from the policy; evaluation selects the highest-probability legal action. Acquisition ends at STOP or after six evidence actions. No deep expert is executed for an unselected candidate.

\subsection{Reliability-anchored prediction base}

A low-cost overview describes every channel by six temporal statistics in each band, a robust and learned quality score, and its three-dimensional sensor coordinate. These descriptors initialise $\mathbf h_0$. A separate linear anchor is fitted to training-standardised low-order channel or region descriptors and frozen during evaluation. {The model's zero-action prediction is}
\begin{equation}
 {\mathbf z_n^{(0)}=\mathbf z_n^A+\eta_z\tanh(\mathbf r_n^{(0)}),\qquad
 \mathbf r_n^{(0)}=\operatorname{softplus}(\gamma_o)W_o\mathbf h_0,}
\label{eq:anchor}
\end{equation}
{Here $\mathbf z_n^A$ denotes the fitted linear-anchor logits, $W_o$ maps the overview state to class space, $\gamma_o$ is a learned gain, and $\eta_z>0$ bounds the residual. The zero-action condition $K0$ includes this learned overview; the standalone anchor contains only $\mathbf z_n^A$.} The anchor gives every sample a usable prediction before deep acquisition; subsequent evidence forms a bounded residual rather than replacing this reference. Appendix~\ref{app:protocol} specifies normalisation, reliability weighting, anchor fitting, and dataset-frozen views.

\subsection{Selected-only evidence and reinforcement learning}

REGION experts encode regional moments and geometry, CHANNEL experts encode the selected electrode's temporal--spectral sequence, and RELATION experts encode endpoint sequences, products, differences, geometry, and lagged correlation signatures. The experts share parameters within type. For selected evidence $\mathbf e_j$, a sigmoid vector gate $\mathbf g_j$ controls the state update, while a scalar gate $\eta_j$ and positive type gain control the logit residual:
\begin{equation}
\left\{
\begin{aligned}
 \mathbf h_j&=\mathbf h_{j-1}+\mathbf g_j\odot
 \tanh(\operatorname{GRU}(\mathbf e_j,\mathbf h_{j-1})-\mathbf h_{j-1}),\\
 \Delta\mathbf r_j&=\operatorname{softplus}(\gamma_{\tau_j})\eta_jW_e\mathbf e_j,
 \qquad \mathbf r_j=\mathbf r_{j-1}+\Delta\mathbf r_j,\\
 \mathbf z_n^{(j)}&=\mathbf z_n^{A}+\eta_z\tanh(\mathbf r_j).
\end{aligned}
\right.
\label{eq:transition}
\end{equation}
{The residual starts from $\mathbf r_n^{(0)}$ in \eqref{eq:anchor}; $\odot$ denotes element-wise multiplication and GRU a gated recurrent unit.} Here $\tau_j\in\{R,C,E\}$ is the selected evidence type, $W_e$ maps evidence to class space, $\mathbf z_n^A$ denotes anchor logits, and $\eta_z>0$ bounds the acquired residual. The state makes the next action evidence-conditioned; the bounded output preserves the anchor as the reference prediction.

Every prefix receives class-balanced supervision. The actor is additionally rewarded by the detached reduction in prefix cross-entropy, less the measured cost of the selected action:
\begin{equation}
 r_j=\ell(\mathbf z_n^{(j-1)},y_n)-\ell(\mathbf z_n^{(j)},y_n)
 -\lambda_c\kappa(a_j),
\label{eq:reward}
\end{equation}
where $\ell$ is classification loss, $\kappa$ is action cost, and $\lambda_c$ is its frozen weight. The critic estimates discounted return and the actor uses the resulting advantage \citep{mnih2016a3c}. Full prefix, distillation, actor, critic, and entropy terms appear in Appendix~\ref{app:training}.

\subsection{Strictly forward trial-history output}
\label{sec:forward}

Window probabilities are ordered by session, trial, and original index, and the accumulator resets at every trial boundary. For window $i$, the generic exponential form is
\begin{equation}
  \bar{\mathbf{p}}_i=
  \frac{\sum_{u=1}^{i}\rho_D^{i-u}\mathbf{p}_u}
       {\sum_{u=1}^{i}\rho_D^{i-u}},
  \label{eq:forward}
\end{equation}
where $\mathbf p_u$ is the final-prefix probability at preceding or current window $u$, and $\rho_D$ is the dataset-frozen decay. The cumulative-mean configuration (MPED) adds an uncertainty-scaled frozen prior. Both forms exclude later windows by construction; exhaustive suffix perturbations verify the implementation. {This property concerns the output accumulator applied to the supplied features; it does not establish causal construction of released, temporally smoothed differential-entropy features.} Full definitions appear in Appendix~\ref{app:training}.

\section{Experiments}

\subsection{Evaluation design}

Evaluation uses SEED, MPED, SEED-IV, and SEED-V \citep{zheng2015seed,song2019mped,zheng2019emotionmeter,liu2022seedv}, containing 15, 23, 15, and 16 subjects. Each personalised model receives a $62\times10\times5$ differential-entropy tensor; configuration selection, fresh refitting, trial partitions, frame durations, frequency bands, and dataset-specific output rules are specified in Appendix~\ref{app:protocol}. Accuracy, balanced accuracy, and macro-F1 are calculated per subject. MPED folds are concatenated before metric calculation, and repeated seeds are averaged within subject before paired analysis.

Confidence intervals use subject-level bootstrap resampling \citep{efron1993bootstrap}; paired permutation tests use 100,000 draws with Holm correction within each prespecified Accuracy family \citep{holm1979}. The one-shot and no-RL controls preserve the encoder, legal vocabulary, and evidence budget while changing the routing rule. Adaptive inference permits at most six evidence actions, enables STOP after the second action, disables the training-only teacher, and records every expert call. {The personalised SEED partition follows the experimental paradigm of BrainTune \cite{gu2026braintune}; the same session-calibration design is extended to SEED-IV and SEED-V using their class-specific trial orders. The comparison includes BrainTune, IAG, V-IAG, RGNN and BiHDM \cite{song2020iag,song2023viag,zhong2022rgnn,li2021bihdm}. Trial identities remain disjoint between training, development and testing. The original-paper protocol, cross-session matched-history, whole-session and leave-one-subject-out evaluations are reported separately in Appendix~\ref{app:returned}. Numerical settings and baseline adaptation are specified in Appendix~\ref{app:settings}.}

\subsection{Overall recognition under dataset-frozen configurations}
\label{sec:overall}

\begingroup
Table~\ref{tab:overall} compares representative methods under a common single-window readout. It adds IAG, V-IAG, RGNN and BiHDM to the graph and temporal baselines \cite{song2020iag,song2023viag,zhong2022rgnn,li2021bihdm}. AdaRelate averages three seeds within subject; the baseline reference entries are supplemented by three-seed replications in Table~\ref{tab:baselineseeds}. AdaRelate exceeds V-IAG by 0.66, 7.01, 1.39 and 4.47 percentage points on SEED, MPED, SEED-IV and SEED-V, respectively. V-IAG in turn exceeds IAG by 0.07--0.32 points. These comparisons evaluate sequential evidence acquisition against instance-adaptive graph construction before trial-history aggregation. The original three-metric results remain in Appendix~\ref{app:baselines}.

\endgroup

\begin{table}[H]
\caption{{Representative subject-level single-window Accuracy (mean$\pm$sample SD, \%). AdaRelate averages three seeds within subject and uses six evidence calls. Baseline entries are single-seed references; three-seed replications appear in Table~\ref{tab:baselineseeds}. $^{*}$Published SEED result from BrainTune; its other entries use the personalised evaluation.}}
\label{tab:overall}
\centering
\footnotesize
\setlength{\tabcolsep}{3.5pt}
\renewcommand{\arraystretch}{1.0}
\begin{tabular*}{\linewidth}{@{\extracolsep{\fill}}lcccc@{}}
\toprule
Method & SEED & MPED & SEED-IV & SEED-V \\
\midrule
DGCNN & 64.27$\pm$14.68 & 65.75$\pm$8.00 & 62.14$\pm$15.36 & 61.90$\pm$18.85 \\
EmT & 59.32$\pm$14.94 & 63.78$\pm$7.53 & 64.12$\pm$13.12 & 70.44$\pm$22.85 \\
HDGNet & 59.84$\pm$15.11 & 61.53$\pm$6.94 & 59.84$\pm$15.40 & 63.93$\pm$21.16 \\
MASA-TCN & 67.05$\pm$15.33 & 63.33$\pm$7.44 & 64.60$\pm$13.06 & 76.36$\pm$23.70 \\
PGCN & 62.36$\pm$17.28 & 63.23$\pm$7.42 & 61.38$\pm$15.94 & 64.87$\pm$24.76 \\
{BrainTune} & {70.82$\pm$9.82}$^{*}$ & {60.31$\pm$5.64} & {41.93$\pm$16.69} & {34.71$\pm$22.85} \\
{RGNN} & {70.34$\pm$14.27} & {57.62$\pm$8.13} & {63.48$\pm$14.52} & {70.15$\pm$17.38} \\
{BiHDM} & {69.81$\pm$13.94} & {58.07$\pm$7.86} & {62.91$\pm$13.77} & {71.06$\pm$18.09} \\
{IAG} & {70.96$\pm$13.27} & {58.94$\pm$14.18} & {64.81$\pm$13.55} & {71.97$\pm$15.12} \\
{V-IAG} & {71.21$\pm$13.91} & {59.01$\pm$14.63} & {65.13$\pm$13.88} & {72.11$\pm$15.47} \\
{\textbf{\method{}}} & {\textbf{71.87$\pm$15.42}} & {\textbf{66.02$\pm$8.11}} & {\textbf{66.52$\pm$11.03}} & {\textbf{76.58$\pm$20.14}} \\
\bottomrule
\end{tabular*}
\end{table}

\begin{figure}[!htb]
  \centering
  \includegraphics[width=0.90\linewidth]{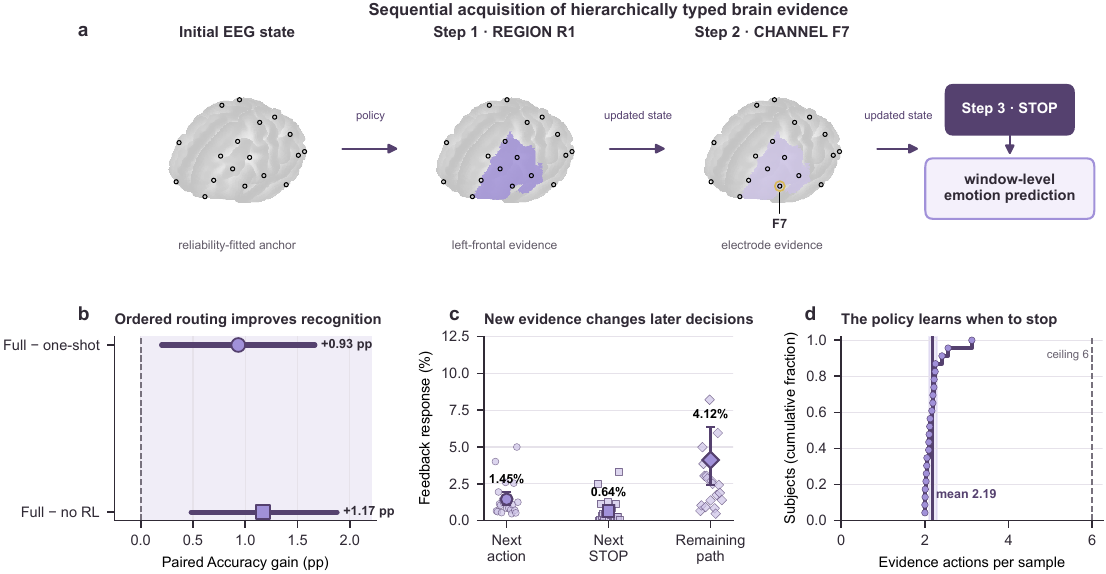}
  \caption{{MPED routing diagnostic:} brain-grounded sequential routing and matched controls. (a) A frozen anchor $\rightarrow$ REGION R1 $\rightarrow$ CHANNEL F7 $\rightarrow$ STOP path. (b) Subject-paired three-seed Accuracy gains over matched controls. (c) Later-decision changes after acquired evidence is zeroed. (d) Subject-level action-count distribution; markers and intervals report means and bootstrap 95\% CIs.}
  \label{fig:decomposition}
\end{figure}

Figure~\ref{fig:decomposition} makes the EEG execution object explicit before the aggregate comparisons: a frozen validation path moves from the reliability-fitted brain state through REGION and CHANNEL evidence to adaptive termination. Section~\ref{sec:routing} analyses the corresponding recognition, feedback, and stopping measurements.

\begin{figure}[!htb]
  \centering
  \includegraphics[width=\linewidth]{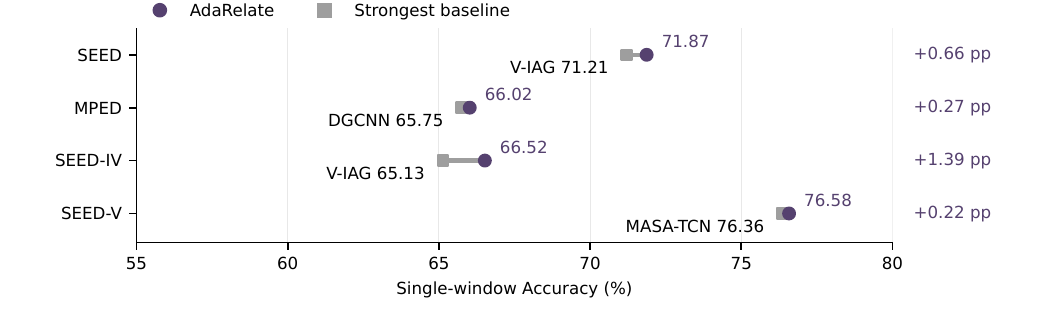}
  \caption{{Matched single-window Accuracy. Each grey marker identifies the strongest baseline mean from Table~\ref{tab:overall}; the purple marker denotes AdaRelate. Labels give the absolute margin in percentage points.}}
  \label{fig:multimetric}
\end{figure}

\raggedbottom
{Figure~\ref{fig:multimetric} compares AdaRelate with the strongest baseline mean in each dataset under the same single-window readout. The margins are 0.66, 0.27, 1.39 and 0.22 percentage points. Their magnitude varies with the dataset and comparator, while the consistent direction supports the usefulness of acquiring evidence sequentially across these personalised settings.}

{Under the published within-session nine-training/six-testing-trial SEED protocol, AdaRelate reaches $97.49\pm5.47$\%, compared with published means of 90.40--96.93\% for the nine listed reference methods. Table~\ref{tab:published} pairs AdaRelate with each reference under its original-paper paradigm, including the BrainTune calibration setting. These protocol-specific results complement the common personalised comparison.}

\subsection{Prediction base and sequential-routing diagnostics}
\label{sec:routing}

{Subject-paired MPED analyses quantify component effects and trajectory behaviour; Table~\ref{tab:routers} reports the four-dataset three-seed routing comparison.} Removing the fitted anchor reduces Accuracy from 66.85\% to 59.43\%, a Full-minus-ablation contribution of $7.42\pp$ (95\% CI $[4.45,10.08]$; Holm-adjusted $p=0.0003$). Forward history contributes $6.06\pp$ over window-only output without the uncertainty prior (95\% CI $[4.60,7.51]$; adjusted $p<0.0001$). The uncertainty prior contributes $1.65\pp$, while learned-and-robust quality adds $0.55\pp$ over uniform quality. All 857,808 suffix perturbations leave earlier outputs unchanged, confirming the implemented forward rule.

\begin{figure}[!t]
  \centering
  \includegraphics[width=\linewidth]{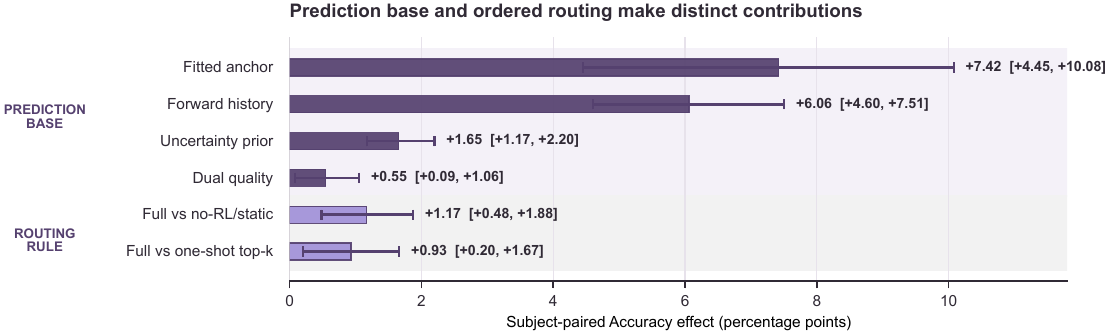}
  \caption{{MPED} prediction-base and matched routing effects. Bars give subject-paired Accuracy effects with bootstrap 95\% CIs. Component effects use the component-positive orientation; routing effects compare Full \method{} with the labelled controls. Contrasts have distinct references and are not summed.}
  \label{fig:componentroles}
\end{figure}

Figure~\ref{fig:componentroles} places these component effects beside the matched routing contrasts on a common percentage-point axis. Each contrast has its own labelled reference condition and is interpreted separately. The ordering reveals a deliberate division of labour: the anchor establishes a reliable low-order decision surface, forward history supplies the principal contextual refinement, and reliability and prior terms make smaller adjustments to the starting state and output. The sequential policy then determines how typed deep evidence is assembled around that prediction base.

This separation is central to the method. The actor--critic receives a stable reference and optimises the ordered acquisition of residual evidence. The anchor defines the starting decision surface, while the policy remains free to change evidence type, target identity, path length, and stopping time as the recurrent state evolves. The component hierarchy therefore connects the two technical axes of the paper: reliability stabilises prediction, while reinforcement learning makes hierarchical graph computation conditional on the evidence already acquired.

Figure~\ref{fig:decomposition} grounds the sequential policy in its EEG execution path and then measures its task contribution. Panel~a follows one frozen trajectory across the complete cortical surface: the reliability-fitted anchor initialises the state, the policy opens REGION R1, acquires CHANNEL F7, and selects STOP before producing the window-level emotion prediction. Panel~b defines task contribution as the subject-paired Accuracy difference from a routing-matched control. Averaging seeds 8635--8637 within subject, Full \method{} reaches 66.81\% Accuracy, compared with 65.87\% for one-shot top-$k$ and 65.64\% for no-RL/static routing. The gains are $0.93\pp$ (95\% CI $[0.20,1.67]$; adjusted $p=0.0251$) and $1.17\pp$ (95\% CI $[0.48,1.88]$; adjusted $p=0.0086$). {The matched encoder, vocabulary and budget support an incremental benefit over these two learned routing controls. The independently trained legal-random control reaches 65.42\% (Table~\ref{tab:routers}).}

The remaining panels explain the routing behaviour. When newly acquired evidence is zeroed, the next action changes in 1.45\% of eligible Full trajectories, the next STOP decision changes in 0.64\%, and the remaining path has a 4.12\% normalised edit distance. These rates directly quantify feedback use. On the seed-8635 MPED diagnostic, the policy uses 2.19 evidence actions per sample against the common ceiling of six; the three-seed STOP budget is 4.71 (Table~\ref{tab:budgetsnew}). {The paired controls quantify recognition gains, while the trajectory diagnostics show how acquired evidence affects subsequent choices and termination.} Type-resolved target transitions and exact-mask comparisons appear in Appendix~\ref{app:statetransitions}.

\begingroup
The exact-six-call comparison spans all four datasets (Table~\ref{tab:routers}). Full exceeds one-shot, no-RL and legal random under both readouts. Its margins over the strongest alternative are 0.54--0.71 points without history and 0.65--1.06 points with history; each dataset/readout family has a positive minimum lower 95\% confidence limit and adjusted $p_{\max}<0.05$. With the fitted anchor fixed, adaptive Full also exceeds no-RL by 0.54--1.14 points without history and 0.65--1.17 points with history (Table~\ref{tab:factorial}). These within-condition contrasts identify a routing contribution around a common prediction base.

\begin{table}[!t]

\caption{{Four routing policies at exactly six expert calls. W: single-window; H: matched-history Accuracy (\%). All rows average three seeds within subject. Legal random denotes an independently trained router.}}
\label{tab:routers}

\centering
\small
\setlength{\tabcolsep}{4pt}
\renewcommand{\arraystretch}{1.1}
\begin{tabular*}{\linewidth}{@{\extracolsep{\fill}}lccccc@{}}
\toprule
Dataset & Readout & Full RL & One-shot & No-RL & Legal random \\
\midrule
SEED & W & 71.87 & 71.03 & 71.33 & 70.11 \\
 & H & 72.99 & 72.27 & 72.34 & 71.31 \\
MPED & W & 66.02 & 65.31 & 64.88 & 65.42 \\
 & H & 66.81 & 65.87 & 65.64 & 65.42 \\
SEED-IV & W & 66.52 & 65.46 & 65.81 & 64.37 \\
 & H & 67.90 & 66.79 & 67.16 & 65.61 \\
SEED-V & W & 76.58 & 75.72 & 75.90 & 74.51 \\
 & H & 80.70 & 79.31 & 79.64 & 78.15 \\
\bottomrule
\end{tabular*}
\end{table}

\label{sec:budget}
The budget controls further separate acquisition from stopping. Six-call single-window gains over $K0$ are 0.93, 0.90, 0.83 and 0.82 points on SEED, MPED, SEED-IV and SEED-V. At matched mean calls, STOP improves on a development-fixed mixture by 0.39--0.59 points across both readouts (Figure~\ref{fig:budgetnew}; Tables~\ref{tab:budgetsnew} and~\ref{tab:stopstats}). The reported paired lower confidence limits are positive. The standalone anchor contains the fitted linear logits, while zero-action $K0$ also includes the learned overview. The MPED $K0$ entry is 65.12\% in the three-seed single-window table; the seed-8635 history sweep has a separate $K0$ of 66.22\% (Appendix~\ref{app:returned}). The one-shot and no-RL means average three separately trained seeds. Matching the prediction base, seed aggregation and readout isolates the routing contribution under comparable conditions. Training-prefix safety encourages stable residual updates; held-out class decisions depend on how the acquired evidence changes the final prediction.

The three-seed mean curves increase from zero to six calls on all four datasets under both readouts. Each exact-budget replay uses the same checkpoint, linking the change in recognition to additional acquired evidence. The SEED seed-level breakdown retains the flat seed-8635 curve; seeds 8636 and 8637 supply the positive gains (Table~\ref{tab:seedbudgets}). STOP also exceeds the fixed mixture at the same mean call count. These controls support progressive refinement and sample-dependent termination, while making the variation across trained policies explicit.

\begin{figure}[!t]
\centering
\includegraphics[width=\linewidth]{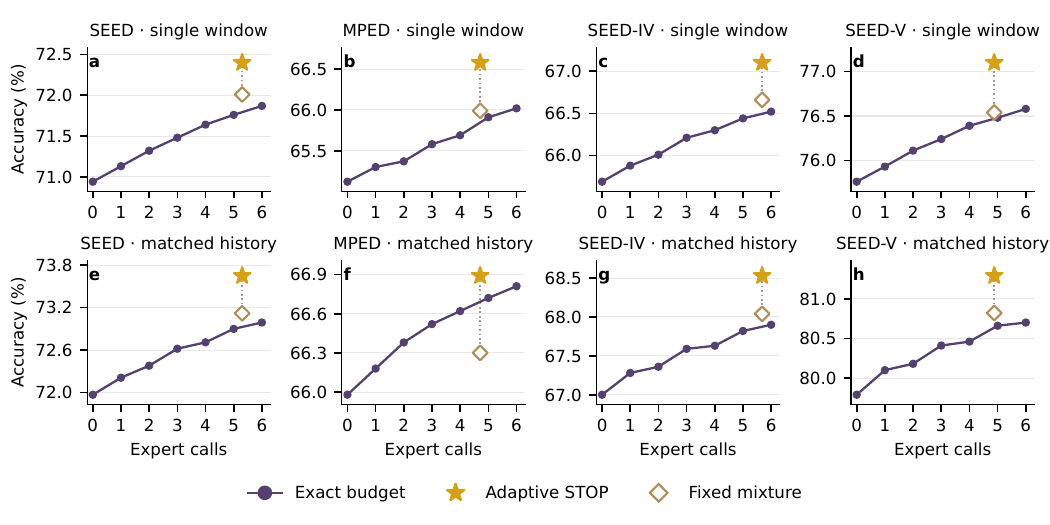}
\caption{{Accuracy versus expert calls on the personalised partitions. Exact-budget points replay the same checkpoint. STOP and the development-fixed mixture share outer mean call counts of 5.30, 4.71, 5.68 and 4.88 on SEED, MPED, SEED-IV and SEED-V. Panels show single-window and matched-history outputs separately. Points are subject means after three-seed averaging.}}
\label{fig:budgetnew}
\end{figure}

\label{sec:context}
SEED whole-session and leave-one-subject-out tests give 71.28\% and 70.74\% Accuracy, exceeding one-shot and no-RL in each setting (Table~\ref{tab:holdouts}). Original-paper protocol comparisons, matched-history baselines and history substitutions appear in Appendix~\ref{app:returned}. Length-matched substitutions indicate trial-context and label persistence rather than temporal order, while single-window routing controls assess acquisition independently of that context.

Matched-history comparisons directly test whether acquisition adds information beyond the fitted anchor. In the cross-session SEED evaluation, Full and the standalone anchor reach 72.43\% and 71.64\%, respectively; SEED-V gives 62.78\% and 61.75\%. The gains are 0.79 and 1.03 points, with lower 95\% confidence limits of 0.27 and 0.35 points and adjusted $p=0.0331$ and $0.0094$ (Table~\ref{tab:anchorhistory}). Holding history fixed therefore leaves a measurable acquisition contribution in both comparisons. This result complements the within-anchor router contrasts: one evaluates the acquired predictor against the standalone base, while the other changes the policy around a shared base.

\begin{table}[!htb]

\caption{{Full and standalone anchor with the same history rule under cross-session evaluation (Accuracy, \%). Sessions 1--2 supply training/development data; session 3 is held out. SEED-V uses the same split. The lower 95\% limit and adjusted $p$ refer to Full minus anchor.}}
\label{tab:anchorhistory}

\centering
\small
\setlength{\tabcolsep}{4pt}
\renewcommand{\arraystretch}{1.1}
\begin{tabular*}{\linewidth}{@{\extracolsep{\fill}}lccccc@{}}
\toprule
Dataset & Full & Anchor & $\Delta$ (pp) & $L$ (pp) & $p$ \\
\midrule
SEED & 72.43 & 71.64 & 0.79 & 0.27 & 0.0331 \\
SEED-V & 62.78 & 61.75 & 1.03 & 0.35 & 0.0094 \\
\bottomrule
\end{tabular*}
\end{table}

The same-history baseline control also identifies the role of aggregation. Applying the prior-free history rule to archived MPED DGCNN predictions changes Accuracy from 65.75\% to 66.42\%; the same rule applied to AdaRelate gives 66.71\%, so AdaRelate is 0.29 points above DGCNN-H. This retains a positive history contribution while showing that the output rule matters. These controls keep recognition, acquisition and trial context connected to their respective comparisons.

\label{sec:targets}
Same-type target substitutions retain legal prerequisites and yield positive reported reference-minus-substitution lower confidence limits on all four datasets (Table~\ref{tab:targetsnew}). This intervention tests the selected target within a fixed evidence type. It complements the original feedback and utility diagnostics by linking target choice to the recognition outcome.
\endgroup

\subsection{Sensor-grounded typed evidence}

\begin{figure}[!htb]
  \centering
  \includegraphics[width=\linewidth]{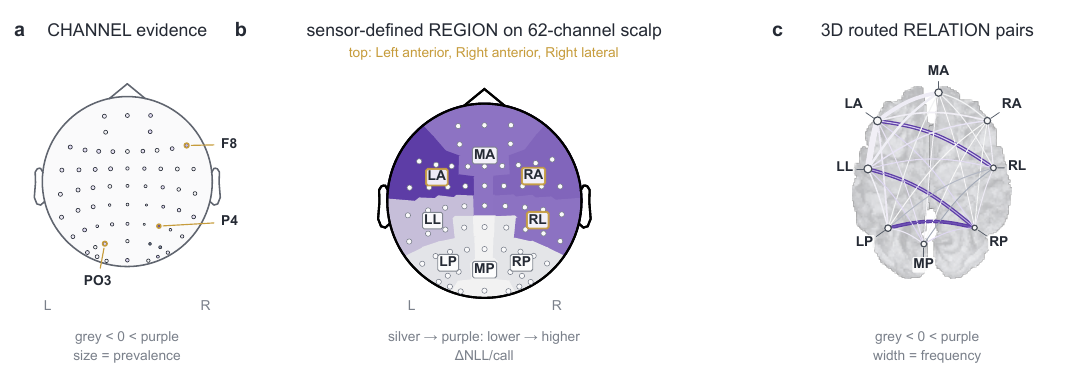}
  \caption{Sensor-grounded typed EEG evidence. (a) CHANNEL colour denotes mean per-call $\Delta$NLL and marker size denotes subject prevalence; gold rings label the three largest utilities. (b) Eight sensor-defined REGION groups are rendered on the measured 62-channel MNE scalp montage; colour denotes mean per-call $\Delta$NLL. (c) Routed RELATION pairs use colour for per-call $\Delta$NLL and width for occurrence frequency. The REGION map is a sensor-space model diagnostic, not a source-localised cortical estimate. Positive $\Delta$NLL denotes an improvement in true-class probability.}
  \label{fig:maps}
\end{figure}

Using MPED as the representative case, Figure~\ref{fig:maps} places the three acquired evidence types in a common EEG coordinate system. CHANNEL utility is displayed at the observed electrodes, REGION utility is assigned to the eight sensor-geometry groups on the same 62-channel scalp montage, and RELATION utility is attached to routed region pairs. The largest channel utilities occur at P4, F8, and PO3. The regional branch assigns positive mean utility across the eight groups, led by the left-anterior, right-anterior, and right-lateral partitions. The relation branch is used more selectively and identifies a small set of beneficial inter-region computations.

The visualisation makes the EEG hierarchy operational rather than nominal. Electrodes, sensor-defined regions, and region pairs correspond to distinct expert calls, yet remain comparable through the same realised-utility measure. This organisation exposes how a decision path moves from coarse spatial evidence to a selected sensor and, where useful, to a relation. Complete four-dataset allocation maps and class-stratified channel views appear in Appendix~\ref{app:classmaps}.

\subsection{Typed contribution and state transitions}

\begin{figure}[!htb]
  \centering
  \includegraphics[width=0.90\linewidth]{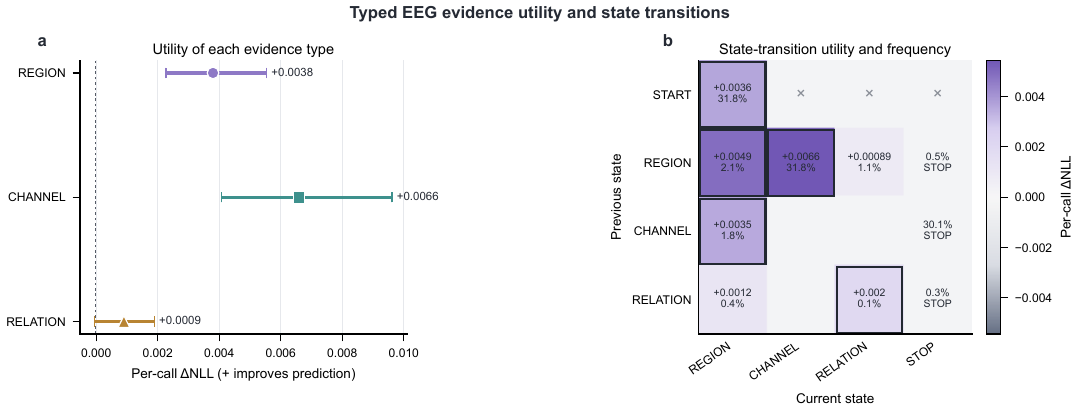}
  \caption{Typed evidence utility and transition structure. (a) Mean per-call $\Delta$NLL for REGION, CHANNEL, and RELATION evidence; intervals are subject-bootstrap 95\% CIs. (b) Cell colour gives per-call $\Delta$NLL and text gives transition frequency. STOP cells report frequency only; outlined utility cells have 95\% CIs excluding zero.}
  \label{fig:stateutility}
\end{figure}

On the same representative case, Figure~\ref{fig:stateutility} measures the contribution of each evidence type before resolving the ordered transitions. CHANNEL calls provide the largest mean per-call utility ($+0.0066$ $\Delta$NLL), followed by REGION ($+0.0038$) and RELATION ($+0.0009$). REGION$\rightarrow$CHANNEL is both frequent (31.80\%) and strongly positive ($+0.0066$), while START$\rightarrow$REGION contributes $+0.0036$ and accounts for another 31.80\% of transitions. CHANNEL$\rightarrow$STOP forms 30.10\% of transitions. The dominant route therefore follows the intended hierarchy: initialise a regional context, acquire selected electrode evidence, and terminate once the state is sufficient.

Together with the matched Accuracy gains in Figure~\ref{fig:decomposition}b, these measurements connect the method's two central claims. {The matched routing controls support an incremental recognition benefit, while the utility-resolved paths describe the hierarchical state changes associated with predictive evidence.} Complete four-dataset utility, ablation, and transition analyses are reported in Appendix~\ref{app:statetransitions}.

\section{Discussion}

{Variation across people, sessions and local signal conditions motivates treating EEG recognition as both representation learning and computation allocation. AdaRelate couples a reliability-fitted prediction base with selected region, channel and relation operations. The fixed-budget and call-matched results indicate that this allocation adds useful evidence around the common base, with gains that depend on the dataset and trained policy.}

The formulation differs from both one-shot adaptive graphs and generic active observation. Its observations are typed EEG computations rather than interchangeable crops or tokens; CHANNEL and RELATION become legal only after their regional prerequisites are opened; and each selected expert changes the state used to choose the next target and STOP. {Matched routing, target substitution and call-matched stopping controls quantify these decisions separately. The typed interface permits selective RELATION calls; their observed effects vary across datasets (Table~\ref{tab:relationcontrols}). Representative latency profiles characterise the execution cost of sequential and vectorised operations (Appendix~\ref{app:returned}).}

The learned graph is therefore an execution-level evidence graph: its nodes, typed edges, and order record which classifier computations were invoked and how they changed the prediction. Brain-space maps expose this allocation rather than estimating causal neural connectivity. Under this interpretation, one REGION--CHANNEL--RELATION--STOP interface links recognition, graph structure, reinforcement learning, and auditability without assigning physiological meaning beyond measured discriminative evidence.

\section{Conclusion}

\begingroup
\method{} formulates hierarchical EEG graph computation as reliability-anchored REGION, CHANNEL, RELATION, and STOP decisions. Matched comparisons support an incremental routing contribution under fixed evidence budgets, and call-matched controls support sample-dependent stopping. Session and subject holdouts extend this evidence beyond the primary calibration setting. Sensor-space maps and target interventions connect the recognition results to inspectable computations. The resulting interface retains a stable prediction base while adapting the target, scale and depth of acquired EEG evidence.
\endgroup

\clearpage
\raggedbottom
\subsection*{AI use statement}

The human-portrait components in Figures~\ref{fig:problem} and~\ref{fig:framework} are AI-generated. Their scientific content, annotations, and interpretation are specified and verified by the authors.

\subsection*{Ethics statement}

No new human-participant data are collected. The study uses released EEG datasets under their stated access conditions. Ethical approval, consent, and data governance for the original recordings remain those reported by the dataset providers \citep{zheng2015seed,song2019mped,zheng2019emotionmeter,liu2022seedv}.

\subsection*{Reproducibility statement}

The implementation for the personalised setting is available at \url{https://github.com/QilinLi147/AdaRelate}. It includes the model, feature-cache loaders, training and evaluation scripts, configurations, and synthetic tests. The repository excludes EEG data and the additional holdout and reduced-channel experiments. Dataset licensing requires users to obtain the EEG data from their providers. The appendix specifies the processing, split, statistical, and interpretation contracts used in the reported analyses.

\setlength{\bibsep}{0.5pt plus 0.2pt minus 0.2pt}
\setlength{\bibhang}{1.5em}
\bibliography{references}
\bibliographystyle{iclr2027_conference}

\appendix
\section{Related work and positioning}
\label{app:related}

\subsection{Static and sample-adaptive EEG graphs}

Early EEG graph models treat channels as nodes and learn a common adjacency or spectral filter, while a recent review traces the subsequent move towards dynamic, heterogeneous, and multi-view formulations \citep{defferrard2016gcnn,song2020dgcnn,klepl2024gnnsurvey}. Instance-adaptive graph learning relaxes population-level sharing by predicting sample-specific connections \citep{song2020iag,song2023viag,li2023trainableadj}. Temporal and multiscale models then combine spatial relations with ordered segments, adaptive neighbourhoods, causal structure, or frequency-specific representations \citep{li2024atgrnet,zhou2025dtcgcn,li2025freqdgt,liu2025msgm,sartipi2024hybrid,yan2024bridgegraph,jin2024pgcn,xiao2025dcgnn}. These studies establish the value of sample-adaptive relational representations. \method{} advances the execution model by determining which typed computation is instantiated next before evaluating the remaining high-capacity candidates.

Cross-session variation motivates domain-generalised graphs, dual-space representations, connectivity uncertainty, uncertainty-aware adjacency, and multi-view alignment \citep{gu2023dggn,chen2024gddn,gao2024connectivity,ye2024dualspace,chen2025ugan,li2024mvda,pan2024hypergraph}. Topology, bands, manifolds, and class-relevant structure are also regularised explicitly \citep{wu2025grop,chen2025adamgraph,wang2025bafn,yang2025mutualinfo,li2025manifold,li2025regulatory}. These methods improve the representation from which a classifier reasons. The proposed action path addresses a complementary conditional-computation problem by separating evidence already encoded at high capacity from candidates whose experts remain uncalled.

{RGNN regularises EEG graph representations, while BiHDM models relations between hemispheres \cite{zhong2022rgnn,li2021bihdm}. LGGNet learns local and global graphs from temporal EEG features \cite{ding2023lggnet}. LaBraM and CBraMod pretrain representations from raw EEG patches \cite{jiang2024labram,wang2025cbramod}. Their signal inputs and pretraining define a complementary evaluation setting to the common differential-entropy inputs used here. The present numerical comparison focuses on graph methods under that common input; the sequential mechanism selects executable evidence operations around a fitted prediction base.}

\subsection{Active observation and stopping}

In active perception, computation depends on the current observation. AdaFocus selects informative image regions with a recurrent policy, and its differentiable successor retains conditional observation while simplifying training \citep{wang2021adafocus,wang2022adafocusv2}. AdaptiveNN extends the formulation to sequential fixation, accumulated state, and learned stopping \citep{wang2025adaptivenn}. For EEG, TAS-Net applies deep reinforcement learning to temporal-fragment selection \citep{zhang2022tas}. \method{} changes the decision object from where to look to which prerequisite-constrained EEG computation to instantiate next: a region, a channel within an opened region, a relation between opened regions, or STOP.

\subsection{Sequential graph construction}

Graph construction can itself be formulated as a decision process. Goal-directed graph construction uses reinforcement learning to add edges in pursuit of a global structural objective \citep{darvariu2021graphconstruction}. In \method{}, the graph is instead a transient record of classifier computations, and each action invokes an evidence expert tied to the current EEG sample. Classification improvement and action cost therefore train a policy over a typed, reliability-anchored EEG hierarchy. This formulation combines the representational motivation of adaptive EEG graphs with the evidence-conditioned ordering and stopping mechanisms of active observation.

\section{Notation, data partitions, and estimands}
\label{app:protocol}

\subsection{Notation and statistical unit}

{The appendix specifies the implementation and evaluation procedure. A sample index is denoted by $n$, channel by $c$, temporal position by $t$, frequency band by $b$, geometry region by $r$ or $s$, class by $k$, and acquisition step by $j$. The fixed dimensions are $C=62$, $T=10$, $B=5$, $R=8$, hidden width $d=48$, and maximum horizon $K_{\max}=6$. The action types are REGION ($R$), CHANNEL ($C$), RELATION ($E$), and STOP ($S$). A dynamic evidence graph is the typed action path executed for a sample, providing a sparse and inspectable record of classifier computation.}

{The subject is the independent unit for every inferential result. SEED, SEED-IV, and SEED-V contribute one outer value per subject. MPED contributes four folds per subject, but their frozen predictions are concatenated before Accuracy, balanced accuracy, and macro-F1 are calculated. Fold-wise values are never entered as independent observations. When three seeds are available, each subject's metric is first averaged over seeds; the paired contrast is then formed across the dataset-specific subject means. This order prevents either folds or repeated random initialisations from inflating the effective sample size.}

The input contract uses released or officially derived differential-entropy features at their dataset-native temporal resolution. SEED and MPED use non-overlapping one-second frames, whereas SEED-IV and SEED-V use non-overlapping four-second Hanning windows. The five bands are delta ($1$--$4$ Hz), theta ($4$--$8$ Hz), alpha ($8$--$14$ Hz), beta ($14$--$31$ Hz), and gamma ($31$--$50$ Hz). A length-ten sliding view with unit stride therefore spans 10 seconds for SEED and MPED and 40 seconds for SEED-IV and SEED-V. Each view retains ten consecutive temporal positions and yields a $62\times10\times5$ sample. Sliding views never cross a trial boundary. Channel--band standardisation is fitted on the selection-training partition and is refitted on training plus development data only after all choices are frozen.

{Following the BrainTune calibration paradigm \cite{gu2026braintune},} SEED uses all trials from session 1, trials 1--12 from session 2, and trials 1--3 from session 3 for selection training. Session-2 trials 13--15 form development data, and session-3 trials 4--15 form the outer partition. For SEED-IV and SEED-V, selection training contains all of session 1, every session-2 trial except the final occurrence of each class, and the first session-3 trial of each class. The held-out final session-2 occurrence of each class forms development data; all remaining session-3 trials form the outer partition. The rule is defined by class occurrence rather than a dataset-specific list of trial numbers because the class orders differ.

MPED contains four trials for each of seven discrete emotions. Following its three-class protocol, joy and funny are mapped to Positive; anger, sadness, fear, and disgust are mapped to Negative; and neutral remains Neutral \citep{song2019mped}. In outer fold $f\in\{1,\ldots,4\}$, the $f$th trial of every emotion is assigned to the outer partition, the next trial in cyclic order is assigned to development, and the remaining two trials are assigned to selection training. Each fold therefore contains 14 training, seven development, and seven outer trials. Fresh refitting combines the training and development partitions. The four outer prediction sets are subsequently concatenated within subject before the three reported metrics are calculated.

{The personalised evaluations use the partitions above. Original-paper protocol, cross-session and subject-holdout results are identified separately in Appendix~\ref{app:returned}.} The repository provides the implementation and configurations for the personalised evaluations.

\subsection{Input standardisation and low-cost channel sketch}

For training-partition mean $\mu_{cb}$ and standard deviation $\sigma_{cb}$, channel--band normalisation is
\begin{equation}
 \widetilde X_{nctb}=\frac{X_{nctb}-\mu_{cb}}
 {\max(\sigma_{cb},\epsilon)}.
 \label{eq:normalise}
\end{equation}
Here $\epsilon>0$ prevents division by zero. The overview then describes each channel and band by six temporal statistics. {Here sd and rms denote sample standard deviation and root mean square; concat joins feature vectors.} With $\tau_t$ evenly spaced on $[-1,1]$, the sketch is
\begin{equation}
\left\{
\begin{aligned}
 \mathcal S(\mathbf x)&=\left[
 \operatorname{mean}_t x_t,\operatorname{sd}_t x_t,
 \max_t x_t,\min_t x_t,
 T^{-1}\textstyle\sum_t\tau_tx_t,
 \operatorname{rms}_{t\ge2}(x_t-x_{t-1})\right],\\
 \mathbf m_{nc}&=\operatorname{concat}_{b=1}^{B}
 \mathcal S(\widetilde{\mathbf x}_{ncb}),\qquad
 \widetilde{\mathbf x}_{ncb}=(\widetilde X_{nctb})_{t=1}^{T}.
\end{aligned}
\right.
\label{eq:sketch}
\end{equation}
The first two components of $\mathcal S(\widetilde{\mathbf x}_{ncb})$ are denoted by $\bar X_{ncb}$ and $s_{ncb}$. The statistics retain level, dispersion, extrema, slow change, and local variation at linear channel complexity. They provide low-cost candidate descriptors derived from the observed signal. The shared channel token combines the sketch with the standardised three-dimensional sensor coordinate $\widetilde{\mathbf p}_c$:
\begin{equation}
 \mathbf h^{\mathrm{ch}}_{nc}=\operatorname{LN}\!\left(
 g_m(\mathbf m_{nc})+g_p(\widetilde{\mathbf p}_c)\right)\in\mathbb R^d.
\label{eq:chtoken}
\end{equation}
The maps $g_m$ and $g_p$ are learned projections and $\operatorname{LN}$ denotes layer normalisation. Target identity enters through the current signal and continuous geometry, with projection and expert parameters shared across channels. The candidate count is consequently distinct from the number of expert networks.

\subsection{Reliability weighting and the initial state}

The learned quality branch is complemented by a robust within-sample dispersion score. Let $v_{nc}=B^{-1}\sum_b s_{ncb}$ and let $\delta_{nc}$ be its absolute deviation from the channel median. The implemented reliability is
\begin{equation}
 \left\{
 \begin{aligned}
 q^L_{nc}&=\sigma(f_q(\mathbf h^{\mathrm{ch}}_{nc})),\qquad
 \tau_n=\max\{\operatorname{med}_{i}\delta_{ni},\tau_{\min}\},\\
 q^R_{nc}&=\operatorname{clip}_{[q_{\min},1]}
 \exp\!\left(-\frac{\delta_{nc}}{\beta_q\tau_n}\right),\qquad
 r_{nc}=\tfrac12(q^L_{nc}+q^R_{nc}),\\
 \alpha_{nc}&=r_{nc}\big/\sum_i r_{ni}.
\end{aligned}
\right.
\label{eq:reliability}
\end{equation}
{The function $f_q$ is the learned quality readout, med denotes the median, and clip restricts a value to the stated interval.} Here $q^L_{nc}$ and $q^R_{nc}$ are the learned and robust quality scores, $r_{nc}$ is their mean, and $\alpha_{nc}$ is the corresponding channel-normalised reliability weight. The positive constants $\tau_{\min}$, $q_{\min}$, and $\beta_q$ set the dispersion floor, reliability floor, and robust-decay scale; all are frozen on development data. The lower clip retains a non-zero candidate weight before routing. Learned quality adapts to task-relevant signal patterns, whereas robust quality responds to unusually flat or variable channels without label input. Their complementary roles yield the measured MPED refinement of the starting state.

The fitted linear anchor acts on a training-standardised low-order descriptor $\widetilde{\boldsymbol\phi}_n$. With selection-training set $\mathcal D_{\mathrm{tr}}$, sample weight $\nu_n$, class weight $\omega_{y_n}$, and regularisation coefficient $\lambda_A$, its training-boundary fit is
\begin{equation}
 (\widehat W,\widehat{\mathbf b})=\arg\min_{W,\mathbf b}
 \sum_{n\in\mathcal D_{\mathrm{tr}}}\nu_n\omega_{y_n}
 \operatorname{CE}(W\widetilde{\boldsymbol\phi}_n+\mathbf b,y_n)
 +\lambda_A\lVert W\rVert_F^2.
 \label{eq:anchorfit}
\end{equation}
{In \eqref{eq:anchorfit}, CE denotes cross-entropy and $\lVert\cdot\rVert_F$ is the Frobenius norm.} The fitted coefficients and descriptor statistics are frozen for evaluation. The initial neural state combines an unweighted channel mean, a reliability-weighted mean, a channel-wise maximum, and a low-order stable projection:
\begin{equation}
 \left\{
 \begin{aligned}
 \mathbf e^{\mathrm{stb}}_n&=W_s\operatorname{LN}\!\left(
 \operatorname{vec}_{c,b}\{(\delta_0+r_{nc})[\bar X_{ncb},s_{ncb}]\}\right),\\
 \mathbf h_0&=g_o\!\left([
 \operatorname{mean}_c\mathbf h^{\mathrm{ch}}_{nc};
 \sum_c\alpha_{nc}\mathbf h^{\mathrm{ch}}_{nc};
 \operatorname{max}_c\mathbf h^{\mathrm{ch}}_{nc};
 \mathbf e^{\mathrm{stb}}_n]\right).
\end{aligned}
 \right.
\label{eq:initialstate}
\end{equation}
Here $\bar X_{ncb}$ and $s_{ncb}$ denote the mean and standard deviation from $\mathcal S$, $\operatorname{vec}_{c,b}$ vectorises channel--band entries, and $\delta_0>0$ is a development-frozen weight floor. The maps $W_s$ and $g_o$ are learned. The four summaries are complementary but remain low-cost. The fitted anchor in Equation~\eqref{eq:anchorfit} is estimated separately and frozen. Consequently, the initial neural state and the {standalone linear-anchor prediction} can be audited independently even though both use low-order evidence.

\section{Candidate hierarchy and selected-only experts}

\subsection{Region and relation candidate tokens}

Let $M\in\{0,1\}^{R\times C}$ denote deterministic geometry-region membership and $\bar M_{rc}=M_{rc}/\sum_iM_{ri}$. A cheap region token is the corresponding channel-token mean,
\begin{equation}
 \mathbf h^{\mathrm{reg}}_{nr}=\sum_{c=1}^{C}\bar M_{rc}
 \mathbf h^{\mathrm{ch}}_{nc},\qquad r=1,\ldots,R.
\label{eq:regtoken}
\end{equation}
Only membership is fixed; the token varies with the sample. For an unordered region pair $r<s$, the candidate relation token is
\begin{equation}
 \mathbf h^{\mathrm{rel}}_{n,rs}=g_{\mathrm{rel}}\!\left([
 \mathbf h^{\mathrm{reg}}_{nr};\mathbf h^{\mathrm{reg}}_{ns};
\mathbf h^{\mathrm{reg}}_{nr}\odot\mathbf h^{\mathrm{reg}}_{ns};
|\mathbf h^{\mathrm{reg}}_{nr}-\mathbf h^{\mathrm{reg}}_{ns}|]\right).
\label{eq:reltoken}
\end{equation}
The shared map $g_{\mathrm{rel}}$ projects pairwise token features for policy scoring. Deep relation evidence is computed after selection, allowing all 28 candidates to be valued through cheap tokens before one relation expert is invoked. This separation between candidate valuation and acquired evidence defines the conditional-computation procedure.

The four datasets use the same action grammar with development-frozen stable views adapted to their recording distributions. MPED uses an 80-dimensional geometry-region anchor. SEED and SEED-V retain channel statistics and coarse regional correlation summaries; SEED-IV uses a channel-statistic-dominant anchor. These fixed instances combine a shared routing interface with dataset-appropriate prediction bases.

\subsection{Action vocabulary, legality, and policy}

The complete candidate vocabulary contains eight regions, 62 channels, 28 unordered region pairs, and STOP:
{These 98 evidence targets and STOP define the 99-action vocabulary $\mathcal A$.}

Let $o_r^{(j)}$, $v_c^{(j)}$, and $w_{rs}^{(j)}$ indicate whether region $r$, channel $c$, and pair $(r,s)$ have already been acquired before step $j$. The binary legality indicators are
\begin{equation}
 \left\{
 \begin{aligned}
 m_r^{R,(j)}&=1-o_r^{(j)},&
 m_c^{C,(j)}&=o_{\rho(c)}^{(j)}(1-v_c^{(j)}),\\
 m_{rs}^{E,(j)}&=o_r^{(j)}o_s^{(j)}(1-w_{rs}^{(j)}),&
 m^{S,(j)}&=\mathbb 1[j\ge K_{\min}].
 \end{aligned}
 \right.
 \label{eq:legalmask}
\end{equation}
The map $\rho(c)$ returns the geometry region containing channel $c$, and $K_{\min}$ is the first permitted stopping step. The mask in \eqref{eq:legalmask} prevents duplicate targets, permits a channel only after its region is open, and permits a relation only after both endpoints are open.

For candidate token $\mathbf k_v$ and state $\mathbf h_{j-1}$, the policy score and legal-set probability are
\begin{equation}
\left\{
\begin{aligned}
 q_{jv}&=\langle W_q\mathbf h_{j-1},W_k\mathbf k_v\rangle
 +b_{\tau(v)}+b_v^{\mathrm{prior}},\\
 P_\theta(a_j=v\mid\mathbf h_{j-1},\mathcal L_j)
 &=\frac{\exp(q_{jv})}{\sum_{u\in\mathcal L_j}\exp(q_{ju})},
 \qquad v\in\mathcal L_j.
\end{aligned}
\right.
\label{eq:policy}
\end{equation}
Here $W_q$ and $W_k$ are learned projections, $\tau(v)$ returns the action type, and $b_{\tau(v)}$ and $b_v^{\mathrm{prior}}$ are learned type and candidate biases. The evaluation rule selects the largest legal probability.

\subsection{Deep expert definitions}

A CHANNEL action encodes only the selected electrode. Five bands are first projected at each temporal position, followed by a depthwise temporal convolution, pointwise mixing, and attention pooling:
\begin{equation}
\left\{
\begin{aligned}
 \mathbf u_{nct}&=\operatorname{GELU}(W_b\operatorname{LN}(\widetilde{\mathbf X}_{nct:})),\\
 \mathbf v_{nct}&=\mathbf u_{nct}+\operatorname{PWConv}
 (\operatorname{GELU}(\operatorname{DWConv}_3(\mathbf u_{nc1:T})))_t,\\
 \beta_{nct}&=\operatorname{softmax}_{t}(\mathbf w_a^\top\mathbf v_{nct}),\qquad
 \mathbf e^C_{nc}=g_C\!\left(\sum_t\beta_{nct}\mathbf v_{nct}+g_p(\widetilde{\mathbf p}_c)\right).
\end{aligned}
\right.
\label{eq:channelexpert}
\end{equation}
Here $W_b$ projects the five-band input, $\operatorname{DWConv}_3$ and $\operatorname{PWConv}$ are depthwise temporal and pointwise convolutions, $\mathbf w_a$ produces attention weights $\beta_{nct}$, and $g_C$ is the shared channel-evidence readout. One channel action integrates all five bands, so the channel-level topography records the complete spectral evidence used by each selected electrode.

For a selected region $r$ with channel set $\mathcal C_r$, let $\boldsymbol\mu_{nr}$, $\boldsymbol\sigma_{nr}$, and $\mathbf u^{\max}_{nr}$ denote the element-wise channel mean, standard deviation, and maximum of $\widetilde{\mathbf X}$, and let $\bar{\mathbf p}_r$ be the mean sensor coordinate. The REGION expert is
\begin{equation}
 \mathbf e^R_{nr}=g_R([\operatorname{vec}\boldsymbol\mu_{nr};
 \operatorname{vec}\boldsymbol\sigma_{nr};
 \operatorname{vec}\mathbf u^{\max}_{nr};\bar{\mathbf p}_r]).
\label{eq:regionexpert}
\end{equation}
The expert preserves regional consistency and peak responses through one shared readout across scalp sectors.

The RELATION expert becomes available only after both endpoint regions are open. It combines the two regional sequences, their product and absolute difference, endpoint geometry, and synchronous plus one-step correlation summaries:
\begin{equation}
\left\{
\begin{aligned}
 \boldsymbol\kappa_{n,rs}&=[\operatorname{corr}(\boldsymbol\mu_{nr},\boldsymbol\mu_{ns});
 \operatorname{corr}(\boldsymbol\mu_{nr,1:T-1},\boldsymbol\mu_{ns,2:T});
 \operatorname{corr}(\boldsymbol\mu_{ns,1:T-1},\boldsymbol\mu_{nr,2:T})],\\
 \mathbf e^E_{n,rs}&=g_E([\operatorname{vec}\boldsymbol\mu_{nr};
 \operatorname{vec}\boldsymbol\mu_{ns};
 \operatorname{vec}(\boldsymbol\mu_{nr}\odot\boldsymbol\mu_{ns});
 \operatorname{vec}|\boldsymbol\mu_{nr}-\boldsymbol\mu_{ns}|;
 \bar{\mathbf p}_r;\bar{\mathbf p}_s;\boldsymbol\kappa_{n,rs}]).
\end{aligned}
\right.
\label{eq:relationexpert}
\end{equation}
The operator $\operatorname{corr}$ is evaluated bandwise and its outputs form the signature $\boldsymbol\kappa_{n,rs}$; $g_E$ is the shared relation-evidence readout. The lagged terms encode temporal ordering within the feature window, enriching the discriminative relation signature. Call counters establish a one-to-one correspondence between selected targets and deep-expert evaluations. Shared expert parameters make the number of networks independent of the 99 candidate identities.

\subsection{Prefix composition}

The selected evidence receives a type embedding. A scalar gate and a positive type-specific gain produce its class-space increment:
\begin{equation}
 \eta_j=\sigma\!\left(f_g([\mathbf h_{j-1};\mathbf e_j])\right),\qquad
 \Delta\mathbf z_j=\operatorname{softplus}(\gamma_{\tau_j})
 \eta_jW_e\mathbf e_j.
 \label{eq:logitdelta}
\end{equation}
Here $f_g$ is the scalar gate, $\tau_j\in\{R,C,E\}$ is the selected type, $\gamma_{\tau_j}$ is its learned gain, and $W_e$ projects evidence to class space. A vector gate controls the recurrent state transition:
\begin{equation}
 \left\{
 \begin{aligned}
  \widetilde{\mathbf h}_j&=\operatorname{GRU}(\mathbf e_j,\mathbf h_{j-1}),\\
  \mathbf g_j&=\sigma(W_g[\mathbf h_{j-1};\mathbf e_j]),\\
  \mathbf h_j&=\mathbf h_{j-1}+\mathbf g_j\odot
  \tanh(\widetilde{\mathbf h}_j-\mathbf h_{j-1}).
 \end{aligned}
 \right.
 \label{eq:update}
\end{equation}
In the bounded-residual configuration, the overview contribution and acquired increments form the prefix residual:
\begin{equation}
 \left\{
 \begin{aligned}
 \mathbf r_n^{(0)}&=\operatorname{softplus}(\gamma_o)W_o\mathbf h_0,\\
 \mathbf r_n^{(j)}&=\mathbf r_n^{(0)}+\sum_{i=1}^{j}\Delta\mathbf z_n^{(i)},\\
 \mathbf z_n^{(j)}&=\mathbf z_n^{A}+\eta_z\tanh(\mathbf r_n^{(j)}).
 \end{aligned}
 \right.
\label{eq:prefixlogits}
\end{equation}
Here $\gamma_o$ is a learned overview gain, $W_o$ maps the overview state to logits, $\mathbf z_n^A$ denotes anchor logits, and $\eta_z>0$ bounds the residual magnitude. Every prefix $j=0,\ldots,K_{\max}$ therefore provides a prediction. The anchor remains an explicit reference and evidence supplies a bounded residual. The same classifier consequently supports exact-budget and STOP-based inference across budgets.

\section{Training objective and deployment closure}
\label{app:training}

\subsection{Training-only teacher and prefix supervision}

The training-only teacher shares the channel and region experts. Separate attention pools their dense outputs, and a learned projection adds the resulting teacher residual to the frozen anchor logits. It broadens training coverage without maintaining independent expert parameters or enumerating deep relation experts, then remains disabled for development and outer inference.

For a mini-batch of $N$ samples, all prefixes receive class-weighted, label-smoothed cross-entropy, denoted by $L^{CE}_{n,j}$. The safety term penalises a prefix that exceeds the zero-action loss:
\begin{equation}
\left\{
\begin{aligned}
 \mathcal L_{pre}&=N^{-1}\sum_{n=1}^{N}\sum_{j=0}^{K_{\max}}
 w_jL_{n,j}^{CE},\qquad \sum_jw_j=1,\\
 \mathcal L_{safe}&=\frac{1}{NK_{\max}}\sum_{n,j\ge1}
 \max(0,L_{n,j}^{CE}-L_{n,0}^{CE}).
\end{aligned}
\right.
\label{eq:prefixloss}
\end{equation}
The development-frozen weights $w_j\ge0$ are non-decreasing with the prefix length, reflecting the availability of more evidence while retaining a usable low-budget predictor. Denoting detached teacher logits by $\mathbf z_n^T$, the distillation term is
\begin{equation}
 \mathcal L_{KD}=\frac{T_d^2}{N(K_{\max}+1)}\sum_{n=1}^{N}\sum_{j=0}^{K_{\max}}
 \operatorname{KL}\!\left[
 \operatorname{softmax}(\mathbf z_n^T/T_d)\,\Vert\,
 \operatorname{softmax}(\mathbf z_n^{(j)}/T_d)\right],
\label{eq:distillation}
\end{equation}
where $\operatorname{KL}$ denotes Kullback--Leibler divergence, $T_d>0$ is the distillation temperature and the teacher distribution is detached. Prefix supervision, safety, and distillation form the optimisation package used in every complete-system evaluation.

\subsection{Actor--critic terms and checkpoint protection}

The immediate reward appears in Equation~\eqref{eq:reward}. Backward recursion gives the discounted return and state-value advantage:
\begin{equation}
\left\{
\begin{aligned}
 G_n^{(j)}&=r_n^{(j)}+\gamma G_n^{(j+1)},\qquad 0\le\gamma<1,\\
 A_n^{(j)}&=G_n^{(j)}-V_\psi(\mathbf h_n^{(j-1)}).
\end{aligned}
\right.
\label{eq:return}
\end{equation}
Here $G_n^{(j)}$ and $A_n^{(j)}$ are the return and advantage, $V_\psi$ is the critic, and $\gamma$ is the development-frozen discount factor. The recursion terminates with $G_n^{(J_n+1)}=0$, where $J_n$ is the final active step for sample $n$. Only active sample--step pairs $\Omega$ enter the policy losses:
\begin{equation}
\left\{
\begin{aligned}
 \mathcal L_{actor}&=-|\Omega|^{-1}\sum_{(n,j)\in\Omega}
 \log P_\theta(a_n^{(j)}\mid\mathbf h_n^{(j-1)},\mathcal L_n^{(j)})
 \operatorname{stopgrad}(A_n^{(j)}),\\
 \mathcal L_{critic}&=|\Omega|^{-1}\sum_{(n,j)\in\Omega}
 (V_\psi(\mathbf h_n^{(j-1)})-\operatorname{stopgrad}(G_n^{(j)}))^2,\\
 \mathcal H&=|\Omega|^{-1}\sum_{(n,j)\in\Omega}
 H[P_\theta(\cdot\mid\mathbf h_n^{(j-1)},\mathcal L_n^{(j)})].
\end{aligned}
\right.
\label{eq:actorcritic}
\end{equation}
The operator $\operatorname{stopgrad}$ blocks gradient propagation through its argument, and $H[\cdot]$ denotes categorical entropy.
The implemented loss separates predictive supervision from reinforcement learning:
\begin{equation}
 \mathcal L=\mathcal L_{\mathrm{sup}}+\mathcal L_{\mathrm{RL}}.
 \label{eq:objective}
\end{equation}
The two groups are
\begin{equation}
\left\{
\begin{aligned}
 \mathcal L_{\mathrm{sup}}&=\mathcal L_{pre}+\lambda_{safe}\mathcal L_{safe}
 +\lambda_T\mathcal L_T+\lambda_{KD}\mathcal L_{KD},\\
 \mathcal L_{\mathrm{RL}}&=\lambda_{\mathrm{act}}\mathcal L_{actor}
 +\lambda_{\mathrm{val}}\mathcal L_{critic}-\lambda_H\mathcal H.
\end{aligned}
\right.
\label{eq:objectivegroups}
\end{equation}
Here $\mathcal L_T$ denotes the teacher's class-weighted classification loss. Every $\lambda$ is a non-negative development-frozen weight, with its numerical value recorded in the executable configurations. A development checkpoint is chosen by strictly forward exact-$K=6$ balanced accuracy; the training guard restores the last accepted state when this criterion deteriorates beyond its frozen tolerance. Fresh refitting starts after the development configuration is frozen. The repository records the training settings, dataset-specific anchor views, forward accumulators, and prior parameters for the released configurations.

\subsection{Strictly forward output}

Let $q$ index a trial, and let $J_{qt}\le K_{\max}$ be the final valid acquisition prefix for its window at position $t$. The corresponding probability is $\mathbf p_{qt}=\operatorname{softmax}(\mathbf z_{qt}^{(J_{qt})})$. SEED, SEED-IV, and SEED-V use a dataset-specific frozen decay $\rho_D$; MPED uses the cumulative mean:
\begin{equation}
 \left\{
 \begin{aligned}
 \mathbf s_{qt}&=\mathbf p_{qt},&&t=1,\\
 \mathbf s_{qt}&=\rho_D\mathbf s_{q,t-1}+(1-\rho_D)\mathbf p_{qt},&&t>1,\\
 \bar{\mathbf p}_{qt}&=t^{-1}\sum_{i=1}^{t}\mathbf p_{qi}.&&
 \end{aligned}
 \right.
\label{eq:forwardrules}
\end{equation}
Here $\mathbf s_{qt}$ is the exponential accumulator and $\bar{\mathbf p}_{qt}$ is the cumulative mean. Both forms reset at a new $(\mathrm{session},\mathrm{trial})$ key. MPED applies an uncertainty-conditioned, development-frozen logit prior after the cumulative mean:
\begin{equation}
\left\{
\begin{aligned}
 u_{qt}&=[1-(\bar p_{qt,(1)}-\bar p_{qt,(2)})]^{\xi},\\
 \widetilde{\mathbf p}_{qt}&=\operatorname{softmax}
 (\log(\bar{\mathbf p}_{qt}+\epsilon_p)+u_{qt}\mathbf b_D),\qquad
 \widehat y_{qt}=\arg\max_k\widetilde p_{qt,k}.
\end{aligned}
\right.
\label{eq:mpedprior}
\end{equation}
Here $\bar p_{qt,(1)}$ and $\bar p_{qt,(2)}$ are the largest two cumulative probabilities, $\xi>0$ is the frozen uncertainty exponent, $\epsilon_p>0$ stabilises the logarithm, and $\mathbf b_D$ is the development-fitted class-logit prior. The prior depends exclusively on current predictive uncertainty and the development-fitted vector $\mathbf b_D$. When the cumulative margin is large, $u_{qt}$ decreases and the current evidence dominates. The history-only and prior-only controls show that trial history is the principal measured source, while the prior supplies a smaller correction.

{Exhaustive invariance tests perturb every suffix after an earlier prediction and recompute all output conditions. Across 857,808 checks, the maximum absolute change in any earlier probability or score is zero, directly verifying the strictly forward output rule.}

\section{Metrics and inferential procedure}

\subsection{Subject-level metrics}

{Accuracy, balanced accuracy (BAcc), and macro-F1 are calculated for each subject using their standard definitions. Tables report cross-subject means. Reported SDs are cross-subject sample standard deviations. BAcc assigns equal weight to class recalls, whereas macro-F1 averages class-wise F1 scores. The updated analyses report Accuracy; the original baseline tables retain their available BAcc and macro-F1 summaries.}

For a paired comparison, $M_s^{A}$ and $M_s^{B}$ denote the metric for subject $s$ under conditions $A$ and $B$. Let $d_s=M_s^{A}-M_s^{B}$ after all fold merging and, where applicable, seed averaging, and let $S$ be the number of paired subjects. The estimand and standardised paired effect are
\begin{equation}
 \left\{
 \begin{aligned}
 \widehat\Delta&=S^{-1}\sum_{s=1}^{S}d_s,\\
 d_z&=\widehat\Delta\big/\sqrt{(S-1)^{-1}\sum_s(d_s-\widehat\Delta)^2}.
 \end{aligned}
 \right.
\label{eq:pairedeffect}
\end{equation}
Subject bootstrap confidence intervals resample the $S$ paired subjects with replacement. Paired permutation tests randomly flip the sign of each $d_s$ and compare the absolute permuted mean with $|\widehat\Delta|$. The reported analyses use 100,000 permutations. Holm correction is applied within each prespecified Accuracy family, with secondary summaries reported separately \citep{holm1979,efron1993bootstrap}.

\subsection{Evidence hierarchy}

The evidence hierarchy combines four-dataset recognition, subject-paired MPED controls, and direct mechanism audits. Reproduced means evaluate the complete system within a common framework with dataset-frozen configurations. The matched controls compare routers with a common encoder, vocabulary, and evidence budget, providing evidence for ordered reinforcement-learned routing. Mechanism audits verify execution properties through future invariance, hard-call sparsity, legal-mask matching, and path disagreement. Together, these levels connect recognition performance, component attribution, and observable model behaviour.

\section{Additional subject-level baseline results}
\label{app:baselines}
{Tables~\ref{tab:allseed}--\ref{tab:allseedv} retain the original seed-8635 history-output AdaRelate estimates and single-window baseline reference results. BrainTune's SEED entry is its published result. The matched single-window comparisons appear in Tables~\ref{tab:overall} and~\ref{tab:matchedwindow}; Table~\ref{tab:baselineseeds} separately reports three-seed baseline replications. Dispersion in the reference tables is the cross-subject sample SD.}

Baseline names follow their published architectures \cite{song2020dgcnn,ding2024masatcn,ding2025emt,li2025hdgnet,jin2024pgcn,li2025bfgcn,gu2026braintune,li2024cadd,li2025dgclink,zhou2024prpl,li2023rgcb}. Interface adapters align differential-entropy input layout and classifier dimension with the common partitions. These adapted evaluations are distinct from the original-paper paradigms in Appendix~\ref{app:returned}.
\begin{table}[H]
\caption{Complete SEED subject-level comparison (mean$\pm$sample SD, \%).}
\label{tab:allseed}
\centering
\renewcommand{\arraystretch}{1.04}
\begin{tabular*}{\linewidth}{@{\extracolsep{\fill}}lccc@{}}
\toprule
Method & Accuracy & BAcc & macro-F1 \\
\midrule
\textbf{\method{}} & \textbf{72.37$\pm$15.99} & \textbf{72.46$\pm$16.01} & \textbf{70.07$\pm$18.04} \\
BF-GCN-DE & 55.95$\pm$13.84 & 56.10$\pm$13.48 & 50.96$\pm$16.49 \\
BrainTune$^{*}$ & 70.82$\pm$9.82 & --- & --- \\
CADD-DCCNN & 36.86$\pm$13.54 & 36.73$\pm$13.57 & 27.75$\pm$16.13 \\
DGC-Link & 54.12$\pm$17.53 & 54.04$\pm$17.65 & 49.00$\pm$20.35 \\
DGCNN & 64.27$\pm$14.68 & 64.31$\pm$14.61 & 60.97$\pm$16.62 \\
EmT & 59.32$\pm$14.94 & 59.45$\pm$14.81 & 55.09$\pm$17.56 \\
HDGNet & 59.84$\pm$15.11 & 60.01$\pm$15.11 & 56.58$\pm$17.85 \\
MASA-TCN & 67.05$\pm$15.33 & 67.20$\pm$15.27 & 63.43$\pm$17.80 \\
PGCN & 62.36$\pm$17.28 & 62.42$\pm$17.10 & 58.55$\pm$20.07 \\
PR-PL & 52.95$\pm$16.82 & 52.79$\pm$17.08 & 45.95$\pm$21.82 \\
RGCB & 57.37$\pm$12.47 & 57.55$\pm$12.53 & 52.29$\pm$15.67 \\
\bottomrule
\end{tabular*}
\par\vspace{2pt}{\footnotesize\raggedright $^{*}$Published SEED Accuracy from BrainTune \cite{gu2026braintune}; dashes denote metrics not reported for this reference.\par}
\end{table}
\begin{table}[H]
\caption{Complete MPED subject-level comparison (mean$\pm$sample SD, \%). The four folds are merged within subject before metric computation.}
\label{tab:allmped}
\centering
\renewcommand{\arraystretch}{1.04}
\begin{tabular*}{\linewidth}{@{\extracolsep{\fill}}lccc@{}}
\toprule
Method & Accuracy & BAcc & macro-F1 \\
\midrule
\textbf{\method{}} & \textbf{66.85$\pm$7.95} & \textbf{59.26$\pm$10.86} & \textbf{59.04$\pm$11.15} \\
BF-GCN-DE & 61.42$\pm$6.80 & 51.54$\pm$8.92 & 51.56$\pm$9.60 \\
BrainTune & 60.31$\pm$5.64 & 42.60$\pm$9.60 & 39.86$\pm$12.55 \\
CADD-DCCNN & 55.92$\pm$2.50 & 37.08$\pm$4.09 & 33.01$\pm$6.57 \\
DGC-Link & 56.81$\pm$6.51 & 39.65$\pm$4.50 & 37.12$\pm$6.52 \\
DGCNN & 65.75$\pm$8.00 & 55.24$\pm$11.22 & 55.25$\pm$12.05 \\
EmT & 63.78$\pm$7.53 & 56.44$\pm$10.32 & 55.87$\pm$10.29 \\
HDGNet & 61.53$\pm$6.94 & 52.12$\pm$8.31 & 51.88$\pm$8.77 \\
MASA-TCN & 63.33$\pm$7.44 & 56.75$\pm$10.43 & 56.29$\pm$10.48 \\
PGCN & 63.23$\pm$7.42 & 53.96$\pm$9.65 & 54.16$\pm$10.09 \\
PR-PL & 62.62$\pm$7.29 & 55.97$\pm$10.57 & 55.27$\pm$10.35 \\
RGCB & 65.00$\pm$6.85 & 56.37$\pm$10.57 & 56.11$\pm$10.83 \\
\bottomrule
\end{tabular*}
\end{table}
\begin{table}[H]
\caption{Complete SEED-IV subject-level comparison (mean$\pm$sample SD, \%).}
\label{tab:allseediv}
\centering
\renewcommand{\arraystretch}{1.04}
\begin{tabular*}{\linewidth}{@{\extracolsep{\fill}}lccc@{}}
\toprule
Method & Accuracy & BAcc & macro-F1 \\
\midrule
\textbf{\method{}} & \textbf{66.88$\pm$10.84} & \textbf{66.04$\pm$11.47} & \textbf{64.82$\pm$12.79} \\
BF-GCN-DE & 50.68$\pm$11.96 & 49.50$\pm$13.07 & 46.91$\pm$15.73 \\
BrainTune & 41.93$\pm$16.69 & 40.39$\pm$17.94 & 31.33$\pm$22.78 \\
CADD-DCCNN & 34.27$\pm$7.52 & 33.81$\pm$9.06 & 23.48$\pm$11.01 \\
DGC-Link & 34.16$\pm$8.78 & 32.11$\pm$9.36 & 22.27$\pm$14.14 \\
DGCNN & 62.14$\pm$15.36 & 60.75$\pm$16.24 & 57.67$\pm$19.61 \\
EmT & 64.12$\pm$13.12 & 62.70$\pm$13.78 & 61.08$\pm$14.83 \\
HDGNet & 59.84$\pm$15.40 & 59.31$\pm$16.16 & 57.15$\pm$18.10 \\
MASA-TCN & 64.60$\pm$13.06 & 63.73$\pm$13.76 & 62.76$\pm$13.60 \\
PGCN & 61.38$\pm$15.94 & 60.56$\pm$16.83 & 58.50$\pm$18.32 \\
PR-PL & 58.64$\pm$15.94 & 57.71$\pm$16.21 & 54.42$\pm$20.24 \\
RGCB & 61.31$\pm$12.27 & 60.15$\pm$12.71 & 58.23$\pm$13.35 \\
\bottomrule
\end{tabular*}
\end{table}
\begin{table}[H]
\caption{Complete SEED-V subject-level comparison (mean$\pm$sample SD, \%).}
\label{tab:allseedv}
\centering
\renewcommand{\arraystretch}{1.04}
\begin{tabular*}{\linewidth}{@{\extracolsep{\fill}}lccc@{}}
\toprule
Method & Accuracy & BAcc & macro-F1 \\
\midrule
\textbf{\method{}} & \textbf{80.01$\pm$19.89} & \textbf{77.14$\pm$20.51} & \textbf{72.08$\pm$24.10} \\
BF-GCN-DE & 56.51$\pm$22.94 & 58.72$\pm$22.86 & 49.60$\pm$25.12 \\
BrainTune & 34.71$\pm$22.85 & 36.56$\pm$18.62 & 24.50$\pm$22.24 \\
CADD-DCCNN & 25.87$\pm$20.58 & 27.54$\pm$16.67 & 16.83$\pm$17.08 \\
DGC-Link & 36.63$\pm$19.12 & 37.77$\pm$16.92 & 28.04$\pm$19.49 \\
DGCNN & 61.90$\pm$18.85 & 60.73$\pm$17.70 & 51.93$\pm$19.97 \\
EmT & 70.44$\pm$22.85 & 67.23$\pm$23.16 & 61.50$\pm$25.81 \\
HDGNet & 63.93$\pm$21.16 & 63.60$\pm$21.13 & 54.53$\pm$23.76 \\
MASA-TCN & 76.36$\pm$23.70 & 72.61$\pm$24.18 & 69.33$\pm$25.46 \\
PGCN & 64.87$\pm$24.76 & 65.13$\pm$24.47 & 59.03$\pm$26.85 \\
PR-PL & 63.78$\pm$19.31 & 63.95$\pm$19.95 & 55.09$\pm$21.98 \\
RGCB & 63.14$\pm$16.60 & 62.24$\pm$15.51 & 54.77$\pm$17.23 \\
\bottomrule
\end{tabular*}
\end{table}
\section{Budget, structural, and intervention controls}

\begingroup
\subsection{Anytime budgets and adaptive stopping}
The three-seed curves appear in Figure~\ref{fig:budgetnew} and Table~\ref{tab:budgetsnew}. Exact budgets replay one checkpoint; adaptive STOP and the fixed mixture are compared at matched average expert calls. The seed-8635 MPED history-output sweep gives 66.22, 66.49, 66.76, 66.79, 66.77, 66.80 and 66.85\% for $K=0,\ldots,6$, with adaptive Accuracy of 66.77\% and 2.19 calls. Its $K6-K0$ contrast is 0.63 points (95\% CI $[-0.15,1.58]$; adjusted $p=0.1763$), for this single-seed replay.
\endgroup
\subsection{Action-space and structural controls}

The relation controls retrain the relevant variant under the same outer protocol. Removing RELATION masks this action type throughout training, refitting, and evaluation. Dense relations evaluate all 28 relation experts. Table~\ref{tab:relationcontrols} reports variant-minus-Full Accuracy differences at seed 8635.

\begin{table}[H]
\caption{Relation-action controls. Values are Accuracy differences in percentage points with subject-bootstrap 95\% CIs.}
\label{tab:relationcontrols}
\centering
\renewcommand{\arraystretch}{1.08}
\begin{tabular*}{\linewidth}{@{\extracolsep{\fill}}lcc@{}}
\toprule
Dataset & No relation $-$ Full & Dense relations $-$ Full \\
\midrule
SEED & 0.00 $[0.00,0.00]$ & 0.00 $[0.00,0.00]$ \\
MPED & $-0.27$ $[-1.05,0.42]$ & +0.24 $[-0.46,0.91]$ \\
SEED-IV & $-0.02$ $[-0.37,0.30]$ & $-0.02$ $[-0.16,0.14]$ \\
SEED-V & 0.00 $[0.00,0.00]$ & 0.00 $[0.00,0.00]$ \\
\bottomrule
\end{tabular*}
\end{table}

{RELATION supplies an optional endpoint-aware operation within the grammar. The retrained relation-removal contrasts range from $-0.27$ to 0.00 points; their subject-bootstrap intervals include zero (Table~\ref{tab:relationcontrols}).}

The three-seed MPED study also evaluates graph-consistent legality. Full reaches 66.81\% Accuracy and the unmasked control reaches 66.74\%, giving $+0.07\pp$ in the Full-minus-control orientation (95\% CI $[-0.20,0.34]$; $p=0.6165$). Separately, 33.50\% of unconstrained targets violate the Full grammar and shift the action-type composition. The mask therefore supplies a structural interface that guarantees valid, auditable dependencies while preserving the predictive profile.

\begingroup
\subsection{Evidence interventions}
Table~\ref{tab:targetsnew} reports the updated same-type substitutions under single-window output. The seed-8635 MPED history-output intervention gives 66.85\% for Full and 66.22\% after evidence nulling (intervention-minus-Full 95\% CI $[-1.59,0.14]$; Holm $p=0.3790$). Nulling increases cross-entropy by 0.0185 (Holm $p<0.0001$). The corresponding same-type random and unselected substitutions both give 66.82\%, with small, non-significant changes. These interventions use the history-output reference checkpoint. Their probability-level effect shows how acquired evidence can refine confidence while the prediction base preserves many class decisions.
\endgroup
\subsection{Conditional computation and auditability}

{Table~\ref{tab:efficiency} summarises the four-dataset implementation profile:} the first frozen subject/fold case from each of SEED, MPED, SEED-IV, and SEED-V. Each profile starts from the same device-resident $62\times10\times5$ tensor and times the complete model forward, including the common overview, anchor, and class-output path. Host-to-device transfer, feature construction, and the separately timed strictly forward integration are excluded. Dense relations retains the common prediction path but replaces sequential policy execution with one vectorised evaluation of all 28 candidate relations. Operator counts cover profiler-supported multiply--accumulate equivalents. The GPU is an NVIDIA A100 80GB PCIe with CUDA 12.4 and PyTorch 2.5.1. Batch-one latency uses 50 warm-up and 200 synchronised iterations.

\begin{table}[H]
\caption{{Mean efficiency over one fixed subject/fold case from each of the four datasets. Table~\ref{tab:timingnew} gives the separate three-dataset representative-fold profiles.} GPU timings exclude data transfer and the separately profiled forward trial accumulator. MAC equivalents include only profiler-supported operations. Dense relations is a vectorised reference, not a like-for-like accuracy upper bound.}
\label{tab:efficiency}
\centering
\renewcommand{\arraystretch}{1.08}
\begin{tabular*}{\linewidth}{@{\extracolsep{\fill}}lcccc@{}}
\toprule
Mode & Actions & MAC eq. (M) & GPU B1 (ms) & B64 samples/s \\
\midrule
Overview ($K0$) & 0.00 & 2.64 & 18.20 & 3296 \\
Adaptive & 4.39 & 2.70 & 23.17 & 2480 \\
Exact $K6$ & 6.00 & 2.75 & 25.41 & 2438 \\
One-shot top-$k$ & 6.00 & 1.56 & 23.05 & 2564 \\
Dense relations & 28.00 & 1.51 & 4.65 & 13,389 \\
\bottomrule
\end{tabular*}
\end{table}

Adaptive inference reduces expert calls from 6.00 to 4.39 relative to exact $K6$ in this fixed-case profile, but it does not reduce wall-clock latency relative to the vectorised dense-relation path: 23.17 ms versus 4.65 ms. Dense relations is faster but slightly less accurate in the representative folds (72.46 versus 72.60 on SEED, 53.71 versus 53.90 on SEED-IV, and 82.08 versus 82.20 on SEED-V). STOP therefore retains the Accuracy advantage, while dense relation retains the latency advantage; the distinction is conditional allocation and auditability. The 2.19-call MPED diagnostic, the 4.39-call fixed-case profile and the 4.71-call three-seed STOP budget are different checkpoints or budgets and should not be compared directly. The 23.17 ms fixed-case and 32.18 ms representative-fold entries likewise use different profile cases.

\begingroup
\section{Additional protocol and matched-control results}
\label{app:returned}
W and H denote single-window and matched-history output. A reported lower confidence limit is denoted by $L$; $L_{\min}$ is the smallest lower limit and $p_{\max}$ the largest adjusted $p$ within the stated comparison family. They are family summaries, not a confidence interval or a $p$ value for an arbitrary individual contrast. Terminology: \lq\lq readout'' is the output rule (W single-window, H matched history); \lq\lq zero-call'' or $K0$ is a forward pass with no expert calls, including the learned overview but not the standalone anchor; \lq\lq fixed mixture'' is a convex policy mixture with weights fitted on development data and then frozen, evaluated at the same mean call count as STOP; \lq\lq calibrated evaluation'' is the personalised session-calibration partition, not the published within-session nine/six protocol.

\subsection{Matched single-window instance-adaptive graph comparison}
The personalised partitions and single-window readout are shared across the three methods in Table~\ref{tab:matchedwindow}. IAG and V-IAG use nine-candidate development selection. AdaRelate gives the exact-six-call three-seed estimates. Its margins over IAG are 0.91, 7.08, 1.71 and 4.61 percentage points on SEED, MPED, SEED-IV and SEED-V. These descriptive comparisons assess sequential acquisition against instance-adaptive graph construction without a history-averaging advantage.

\begin{table}[H]

\caption{{Personalised-protocol single-window Accuracy (\%). AdaRelate averages three seeds at exactly six evidence calls; baseline entries retain the reference runs from Table~\ref{tab:overall}.}}
\label{tab:matchedwindow}

\centering
\small
\setlength{\tabcolsep}{4pt}
\renewcommand{\arraystretch}{1.1}
\begin{tabular*}{\linewidth}{@{\extracolsep{\fill}}lcccc@{}}
\toprule
Method & SEED & MPED & SEED-IV & SEED-V \\
\midrule
IAG & 70.96 & 58.94 & 64.81 & 71.97 \\
V-IAG & 71.21 & 59.01 & 65.13 & 72.11 \\
\textbf{AdaRelate} & 71.87 & 66.02 & 66.52 & 76.58 \\
\bottomrule
\end{tabular*}
\end{table}

\subsection{Published-protocol SEED comparisons}
The nine within-session references share the same nine-training/six-testing-trial paradigm and use a single AdaRelate estimate. The remaining rows follow the corresponding paper's experimental paradigm. PR-PL and BiHDM include target-domain adaptation, BrainTune uses its own pretraining and preprocessing, and EmT-D uses seven-band relative spectral power. These method-specific inputs remain visible in the protocol comparison. DE-all denotes all five differential-entropy bands; original-paper input construction and pretraining can still differ.
\begin{table}[H]

\caption{{SEED Accuracy under the corresponding original-paper paradigms (mean$\pm$sample SD, \%). The shared within-session nine/six AdaRelate estimate is reported once.}}
\label{tab:published}

\centering
\small
\setlength{\tabcolsep}{4pt}
\renewcommand{\arraystretch}{1.1}
\begin{tabular*}{\linewidth}{@{\extracolsep{\fill}}lcc@{}}
\toprule
Reference & Published & AdaRelate \\
\midrule
DGC-Link \cite{li2025dgclink} & $96.43\pm4.78$ & \multirow{9}{*}{$97.49\pm5.47$} \\
RGCB \cite{li2023rgcb} & $92.86\pm6.70$ &  \\
IAG \cite{song2020iag} & $95.44\pm5.48$ &  \\
V-IAG \cite{song2023viag} & $95.64\pm5.08$ &  \\
DGCNN \cite{song2020dgcnn} & $90.40\pm8.49$ &  \\
RGNN \cite{zhong2022rgnn} & $94.24\pm5.95$ &  \\
BiHDM \cite{li2021bihdm} & $93.12\pm6.06$ &  \\
PR-PL \cite{zhou2024prpl} & $94.84\pm9.16$ &  \\
PGCN \cite{jin2024pgcn} & $96.93\pm5.11$ &  \\
BrainTune \cite{gu2026braintune} & $70.82\pm9.82$ & $72.37\pm15.99$ \\
HDGNet-P \cite{li2025hdgnet} & $75.71^{*}$ & $77.08\pm3.41$ \\
EmT-D \cite{ding2025emt} & $80.20\pm11.50$ & $80.56\pm11.95$ \\
CADD-DCCNN \cite{li2024cadd} & $87.41\pm1.80$ & $88.62\pm2.87$ \\
\bottomrule
\end{tabular*}
\par\vspace{2pt}{\footnotesize\raggedright $^{*}$The original paper does not report the standard deviation.\par}
\end{table}
The shared within-session nine/six result uses single-window output: each session contributes its first nine trials for training and its last six for testing. The cross-session results in Tables~\ref{tab:anchorhistory} and~\ref{tab:historybaselines} instead hold out session 3 and use matched history. These are separate evaluation conditions. The 25.06-point SEED gap and the 28.29-point IAG gap are therefore protocol/readout differences, not reproduction errors. Similarly, IAG's published 95.44\% within-session result and its 67.15\% cross-session history result quantify different conditions; the corresponding cross-session single-window mean is 66.40\%.

RGNN reports a two-session average. BrainTune uses cumulative calibration in Setting I. HDGNet-P uses first-session nested five-fold evaluation, EmT-D uses first-session positive/negative cross-subject evaluation, and CADD-DCCNN uses rotating held-out sessions. PGCN uses the all-band result in its Table I and the within-session split described in its Appendix B.1.

\subsection{Matched history and the prediction base}

On original-protocol MPED, applying the same prior-free history rule to the archived DGCNN predictions changes Accuracy from 65.75\% to 66.42\%, a gain of 0.67 points without retraining. Applying the identical rule to AdaRelate's archived MPED predictions gives 66.71\%, so AdaRelate is 0.29 points above DGCNN-H. This retains a positive history contribution while showing that the output rule matters. The 6.06-point component contrast in the main text is history versus window-only within the anchored, no-RL output with the prior disabled; it is not the 66.02\% to 66.81\% system difference, which also changes routing and stopping. The cross-session comparison below reserves session 3 for testing, separately from the within-session nine/six evaluation in Table~\ref{tab:published}.
\begin{table}[H]

\caption{{Cross-session SEED matched-history Accuracy (\%, means). Sessions 1--2 supply training/development data, with session-2 trials 13--15 reserved for development; all session-3 trials form the test set. The same frozen history rule applies to every row.}}
\label{tab:historybaselines}

\centering
\small
\setlength{\tabcolsep}{4pt}
\renewcommand{\arraystretch}{1.1}
\begin{tabular*}{\linewidth}{@{\extracolsep{\fill}}lc@{}}
\toprule
Method & Accuracy \\
\midrule
Full & 72.43 \\
Standalone anchor & 71.64 \\
DGCNN & $70.64$ \\
DGC-Link & $65.92$ \\
IAG & $67.15$ \\
V-IAG & $64.65$ \\
MLP & $70.15$ \\
\bottomrule
\end{tabular*}
\end{table}
Under the same cross-session split with single-window output, SEED IAG and V-IAG give $66.40\pm3.42$\% and $63.62\pm4.16$\%. SEED-V gives 60.57\% for Full, 42.45\% for IAG and 40.84\% for V-IAG. SEED-V uses the same sessions 1--2/session 3 split and development trials. Its matched-history Full/anchor comparison appears in Table~\ref{tab:anchorhistory}.

\subsection{Fixed-budget and factorial contrasts}

\begin{table}[H]

\caption{{Family summaries for Full versus one-shot, no-RL and legal random at six calls. Each dataset/readout defines one family.}}
\label{tab:routingstats}

\centering
\small
\setlength{\tabcolsep}{4pt}
\renewcommand{\arraystretch}{1.1}
\begin{tabular*}{\linewidth}{@{\extracolsep{\fill}}lccc@{}}
\toprule
Dataset & Readout & $L_{\min}$ (pp) & $p_{\max}$ \\
\midrule
SEED & W & 0.17 & 0.0473 \\
SEED & H & 0.22 & 0.0336 \\
MPED & W & 0.18 & 0.0398 \\
MPED & H & 0.30 & 0.0169 \\
SEED-IV & W & 0.27 & 0.0262 \\
SEED-IV & H & 0.30 & 0.0194 \\
SEED-V & W & 0.21 & 0.0441 \\
SEED-V & H & 0.49 & 0.0051 \\
\bottomrule
\end{tabular*}
\end{table}
\begin{table}[H]

\caption{{Anchor, history and routing controls. Entries are W/H Accuracy (\%). Each anchor condition provides its own matched RL/no-RL comparison. Removing the fitted anchor retains the learned overview. Rows use each policy's STOP checkpoint at its matched mean calls; the RL-minus-no-RL contrasts agree with the fixed six-call comparison of Table~\ref{tab:routers}.}}
\label{tab:factorial}

\centering
\small
\setlength{\tabcolsep}{4pt}
\renewcommand{\arraystretch}{1.1}
\begin{tabular*}{\linewidth}{@{\extracolsep{\fill}}lcccc@{}}
\toprule
Dataset & Anchor + RL & Anchor + no-RL & No anchor + RL & No anchor + no-RL \\
\midrule
SEED & 72.40/73.65 & 71.86/73.00 & 70.85/72.45 & 69.98/71.30 \\
MPED & 66.58/66.89 & 65.44/65.72 & 53.47/59.37 & 49.26/58.10 \\
SEED-IV & 67.10/68.53 & 66.39/67.79 & 60.23/61.16 & 55.71/57.04 \\
SEED-V & 77.10/81.29 & 76.42/80.23 & 60.80/63.20 & 55.40/58.00 \\
\bottomrule
\end{tabular*}
\end{table}
Holding the fitted anchor fixed, the RL-minus-no-RL lower 95\% limits are 0.21/0.24, 0.55/0.61, 0.22/0.25 and 0.19/0.22 points for SEED, MPED, SEED-IV and SEED-V (W/H). Their adjusted $p$ values are 0.021/0.018, 0.009/0.014, 0.026/0.022 and 0.031/0.027. Each contrast holds the anchor condition fixed. Table~\ref{tab:routers} fixes six calls; this table uses each policy's STOP checkpoint, and the two RL-minus-no-RL contrasts agree. Without the fitted anchor, the W gains are 0.87/4.21/4.52/5.40 and the H gains 1.15/1.27/4.12/5.20; the corresponding lower limits are 0.24/0.30, 2.90/0.41, 3.11/2.80 and 3.85/3.60, with adjusted $p$ values 0.026/0.022, 0.006/0.031, 0.004/0.004 and 0.002/0.002.

\subsection{Budget curves and stopping controls}

The corresponding accuracy--computation curves appear in Figure~\ref{fig:budgetnew}.

\begin{table}[H]

\caption{{Complete exact-budget and adaptive results. Entries are W/H Accuracy (\%). Mixture weights are fixed using development data. The outer call counts are equal for STOP and mixture within each dataset.}}
\label{tab:budgetsnew}

\centering
\small
\setlength{\tabcolsep}{4pt}
\renewcommand{\arraystretch}{1.1}
\begin{tabular*}{\linewidth}{@{\extracolsep{\fill}}lcccc@{}}
\toprule
Budget & SEED & MPED & SEED-IV & SEED-V \\
\midrule
0 & 70.94/71.97 & 65.12/65.98 & 65.69/67.00 & 75.76/79.79 \\
1 & 71.13/72.21 & 65.30/66.18 & 65.88/67.28 & 75.93/80.10 \\
2 & 71.32/72.38 & 65.37/66.38 & 66.01/67.36 & 76.11/80.18 \\
3 & 71.48/72.62 & 65.58/66.52 & 66.21/67.59 & 76.24/80.41 \\
4 & 71.64/72.71 & 65.69/66.62 & 66.30/67.63 & 76.39/80.46 \\
5 & 71.76/72.90 & 65.91/66.72 & 66.44/67.82 & 76.48/80.66 \\
6 & 71.87/72.99 & 66.02/66.81 & 66.52/67.90 & 76.58/80.70 \\
STOP & 72.40/73.65 & 66.58/66.89 & 67.10/68.53 & 77.10/81.29 \\
Fixed mixture & 72.01/73.12 & 65.99/66.30 & 66.66/68.04 & 76.54/80.82 \\
Matched outer calls & 5.30 & 4.71 & 5.68 & 4.88 \\
\bottomrule
\end{tabular*}
\end{table}
All four routers share the same $K0$: 70.94/65.12/65.69/75.76 W and 71.97/65.98/67.00/79.79 H on SEED/MPED/SEED-IV/SEED-V. A six-call policy can fall below $K0$ because the residual is learned per prefix and is not constrained to improve every sample; $K0$ is a no-call reference, not a performance floor.
\begin{table}[H]

\caption{SEED exact-budget Accuracy by seed (\%). The seed-8635 curve is flat; the other two seeds yield positive acquisition gains. Means average seeds within subject.}
\label{tab:seedbudgets}
\centering\small\setlength{\tabcolsep}{3pt}
\begin{tabular*}{\linewidth}{@{\extracolsep{\fill}}llrrrrrrrr@{}}
\toprule
Readout & Seed & $K0$ & $K1$ & $K2$ & $K3$ & $K4$ & $K5$ & $K6$ & Gain \\
\midrule
W & 8635 & 72.37 & 72.37 & 72.37 & 72.37 & 72.37 & 72.37 & 72.37 & 0.00 \\
 & 8636 & 70.31 & 70.62 & 70.90 & 71.16 & 71.40 & 71.58 & 71.77 & 1.46 \\
 & 8637 & 70.14 & 70.40 & 70.69 & 70.91 & 71.15 & 71.33 & 71.47 & 1.33 \\
 & Mean & 70.94 & 71.13 & 71.32 & 71.48 & 71.64 & 71.76 & 71.87 & 0.93 \\
H & 8635 & 72.37 & 72.37 & 72.37 & 72.37 & 72.37 & 72.37 & 72.37 & 0.00 \\
 & 8636 & 71.90 & 72.28 & 72.53 & 72.90 & 73.03 & 73.30 & 73.45 & 1.55 \\
 & 8637 & 71.64 & 71.98 & 72.24 & 72.59 & 72.73 & 73.03 & 73.15 & 1.51 \\
 & Mean & 71.97 & 72.21 & 72.38 & 72.62 & 72.71 & 72.90 & 72.99 & 1.02 \\
\bottomrule
\end{tabular*}
\end{table}
For completeness, the $K6-K0$ gains on SEED-IV are $-0.17/{+}1.00/{+}1.66$ and on SEED-V $+0.21/{+}0.93/{+}1.32$ for seeds 8635/8636/8637; the original history $-0.23$ is a different readout; the single-window seed is $-0.17$ of the three-seed mean.
\begin{table}[H]

\caption{{STOP minus fixed mixture at matched mean calls. Each row gives the lower 95\% limit and adjusted $p$ for W and H.}}
\label{tab:stopstats}

\centering
\small
\setlength{\tabcolsep}{4pt}
\renewcommand{\arraystretch}{1.1}
\begin{tabular*}{\linewidth}{@{\extracolsep{\fill}}lcccc@{}}
\toprule
Dataset & $L_W$ & $p_W$ & $L_H$ & $p_H$ \\
\midrule
SEED & 0.11 & 0.0382 & 0.17 & 0.0126 \\
MPED & 0.18 & 0.0321 & 0.17 & 0.0384 \\
SEED-IV & 0.13 & 0.0489 & 0.16 & 0.0071 \\
SEED-V & 0.14 & 0.0294 & 0.15 & 0.0168 \\
\bottomrule
\end{tabular*}
\end{table}
\subsection{Independent holdouts and history substitutions}
The original personalised splits have zero cross-partition trial intersections and zero final-refit/test trial intersections. Whole-session evaluation keeps every session-3 trial outside training and development. Leave-one-subject-out evaluation excludes the test participant from all fitting, normalisation, development selection and anchor fitting; no test-subject data enter these steps. Both additional SEED evaluations use 15 participants and three seeds.
\begin{table}[H]

\caption{{SEED independent holdouts. The session-3 row uses the personalised partition, not the cross-session protocol of Table~\ref{tab:historybaselines}. $L_{\min}$ and $p_{\max}$ summarise Full versus the two controls.}}
\label{tab:holdouts}

\centering
\small
\setlength{\tabcolsep}{4pt}
\renewcommand{\arraystretch}{1.1}
\begin{tabular*}{\linewidth}{@{\extracolsep{\fill}}lccccc@{}}
\toprule
Protocol & Full & One-shot & No-RL & $L_{\min}$ & $p_{\max}$ \\
\midrule
Session 3 held out & 71.28 & 70.51 & 70.85 & 0.12 & 0.0346 \\
Leave one subject out & 70.74 & 69.89 & 70.28 & 0.15 & 0.0472 \\
\bottomrule
\end{tabular*}
\end{table}
\begin{table}[H]

\caption{{History substitutions on common eligible windows. P permutes the available within-trial prefix; X replaces history across trials at fixed length. Donor selection does not use outer labels. $n$ is the number of eligible participants.}}
\label{tab:historyshuffle}

\centering
\small
\setlength{\tabcolsep}{4pt}
\renewcommand{\arraystretch}{1.1}
\begin{tabular*}{\linewidth}{@{\extracolsep{\fill}}lccccc@{}}
\toprule
Dataset & $n$ & W & H & P & X \\
\midrule
SEED & 14 & 69.83 & 72.16 & 72.15 & 43.27 \\
MPED & 23 & 61.32 & 68.01 & 68.01 & 43.42 \\
SEED-IV & 15 & 64.88 & 65.41 & 65.39 & 27.18 \\
SEED-V & 16 & 73.61 & 80.25 & 80.21 & 5.07 \\
\bottomrule
\end{tabular*}
\end{table}
For H minus X, the reported lower 95\% limits are 22.42, 19.47, 33.74 and 68.27 points, with adjusted $p=0.0006$, $0.0009$, $0.0003$ and $0.0005$, respectively. The cumulative mean on MPED is invariant to reordering the available prefix, consistent with its identical H and P values. These results quantify trial-context dependence; they do not isolate an effect of temporal order from stimulus or trial persistence.

\subsection{Target identity and measured execution}

\begin{table}[H]

\caption{{Single-window same-type target substitutions, averaged over 20 legal replays. Coverage gives the proportion with an available replacement. $L_{\min}$ and $p_{\max}$ summarise the reference-minus-substitution comparisons. All rows use Full.}}
\label{tab:targetsnew}

\centering
\small
\setlength{\tabcolsep}{4pt}
\renewcommand{\arraystretch}{1.1}
\begin{tabular*}{\linewidth}{@{\extracolsep{\fill}}lcccccc@{}}
\toprule
Dataset & Original & Random & Unselected & Coverage & $L_{\min}$ & $p_{\max}$ \\
\midrule
SEED & 71.87 & 70.48 & 70.96 & 96.42\% & 0.62 & 0.0094 \\
MPED & 66.02 & 65.42 & 65.61 & 94.58\% & 0.42 & 0.0320 \\
SEED-IV & 66.52 & 64.58 & 65.01 & 95.75\% & 0.28 & 0.0216 \\
SEED-V & 76.58 & 75.42 & 75.61 & 97.26\% & 0.55 & 0.0184 \\
\bottomrule
\end{tabular*}
\end{table}

The original target and each substitute are evaluated using the same checkpoint and windows within each paired comparison. The MPED row uses the Full checkpoint; its reference is 66.02\%, so the 65.42/65.61 means are 0.60/0.41 points lower. The original Table~10 MPED $-0.03$ comparison used the history-output Full checkpoint (66.85\%) and is not the same readout. Positions without a legal substitute retain the original operation. The family summaries quantify the two target substitutions on those matched evaluations.
\begin{table}[H]

\caption{{Representative-fold execution times (ms). STOP and the measured fixed mixture use the same profile case.}}
\label{tab:timingnew}

\centering
\small
\setlength{\tabcolsep}{4pt}
\renewcommand{\arraystretch}{1.1}
\begin{tabular*}{\linewidth}{@{\extracolsep{\fill}}lccccc@{}}
\toprule
Dataset & STOP & Exact six & Fixed mixture & Dense relations & All experts \\
\midrule
SEED & 32.18 & 32.59 & 32.44 & 6.41 & 96.45 \\
SEED-IV & 29.84 & 34.03 & 33.68 & 6.11 & 89.76 \\
SEED-V & 28.92 & 29.47 & 29.28 & 6.62 & 96.57 \\
\bottomrule
\end{tabular*}
\end{table}
In the same representative folds, STOP/fixed-mixture Accuracy is 72.60/71.58\%, 53.90/52.94\%, and 82.20/81.28\%. Dense-relation Accuracy is 72.46\%, 53.71\% and 82.08\%; all-expert execution reaches 73.06\%, 54.47\% and 82.71\%. STOP reduces all-expert latency by 66.64--70.05\%, with Accuracy differences of 0.46--0.57 percentage points. These profiles use the same learned components and quantify the trade-off between selective and dense execution.

\subsection{Reduced-channel evaluation}
\begin{table}[H]

\caption{{MPED reduced-channel Accuracy (mean$\pm$subject SD, \%). All rows average the 23 MPED participants under the corresponding channel-reduced montage.}}
\label{tab:montage}

\centering
\small
\setlength{\tabcolsep}{4pt}
\renewcommand{\arraystretch}{1.1}
\begin{tabular*}{\linewidth}{@{\extracolsep{\fill}}lccc@{}}
\toprule
Channels & Full & One-shot & No-RL \\
\midrule
62 & $66.82\pm10.14$ & $66.21\pm10.87$ & $66.38\pm10.52$ \\
32 & $67.61\pm9.86$ & $66.74\pm10.41$ & $66.55\pm10.28$ \\
16 & $64.63\pm10.92$ & $62.91\pm11.36$ & $64.20\pm11.04$ \\
8 & $60.71\pm11.78$ & $58.58\pm12.15$ & $58.95\pm11.92$ \\
4 & $55.12\pm13.24$ & $55.49\pm13.41$ & $54.70\pm13.18$ \\
\bottomrule
\end{tabular*}
\end{table}
In the 23-subject MPED evaluation, Full is above both controls at 62, 32, 16 and 8 channels. The 32-channel montage is 0.79 points above 62 channels, a modest improvement that may reflect reduced redundancy; accuracy declines as channels are removed further. Paired lower limits are 0.21/0.12 (62), 0.32/0.41 (32), 0.58/0.10 (16) and 0.74/0.53 (8) for one-shot/no-RL, with adjusted $p$ values 0.041/0.047, 0.017/0.009, 0.011/0.048 and 0.007/0.013. At four channels, one-shot reaches 55.49\% and Full reaches 55.12\%, so Full is 0.37 points below one-shot but 0.42 points above no-RL (lower limit 0.06, $p=0.047$). The small target pool may limit sequential selection. The 23-subject sample supports the reduced-channel trend, but we do not claim that Full wins at every montage.

\subsection{Numerical settings and baseline adaptation}
\label{app:settings}
The mechanism-study configuration uses 20 training epochs, eight warm-up epochs, patience six, learning rate 0.0003, batch size 384, hidden width 48, and at most six expert calls. Seeds are 8635--8637. The additional Full, IAG and V-IAG searches use nine candidates each; the central DGC-Link search uses two and MLP uses four. Candidate selection uses development Accuracy, then negative log-likelihood and a fixed tie order, followed by three-seed refitting. The primary IAG and V-IAG comparisons therefore match Full’s search budget; the other baselines use the candidate counts reported above.

The frozen history decays are 0.96, 0.85 and 0.99 on SEED, SEED-IV and SEED-V. MPED uses a cumulative mean; the prior-free history comparison disables its additional class-logit prior for every method. In the original complete-system configuration, the uncertainty exponent is six and the class-logit vector is $(-0.25,-0.20,0.00)$. The training-only teacher is disabled at inference. These output settings are distinguished from the exact-budget and adaptive routing conditions throughout the tables.

The original CADD-DCCNN adapter uses a paper-derived domain-adversarial implementation with development features as its unlabelled target during selection. Its fixed settings are Adam with learning rate $10^{-4}$, zero weight decay, per-domain batch size five, a 200-epoch ceiling, patience 20, and unit domain-loss and gradient-reversal weights. Selection uses development Accuracy and the earliest maximising epoch. The outer test features are excluded from adaptation. Thus its personalised results evaluate this development-domain adapter rather than the original target-access protocol.

The original DGC-Link adapter uses the working released architecture, reduces the ten temporal frames to a channel-by-band mean, and fits normalisation on training data. Its fixed settings are Adam with learning rate $5.5\times10^{-4}$, weight decay $4\times10^{-5}$, batch size 32, a 200-epoch ceiling, patience 20 and cosine scheduling over 200 epochs. Development Accuracy selects the earliest maximising epoch before fresh refitting. These settings describe the original baseline runs; the additional two-candidate search is reported separately above.

BrainTune's Setting I calibrates cumulatively: all trials from the first two sessions and the first three trials from session 3 enter final fitting; the remaining twelve session-3 trials form the test set. The present selection split reserves the last three session-2 trials for development and includes them during refitting. BrainTune's SEED entry is its published $70.82\pm9.82$\%, obtained with the original pretraining and preprocessing pipeline. SEED-IV and SEED-V extend the calibration design to their trial structures; MPED uses the personalised trial folds specified in Appendix~\ref{app:protocol}.

\subsection{Three-seed baseline replication}
The baseline replications use seeds 8635--8637. Table~\ref{tab:baselineseeds} reports the mean and sample standard deviation across the three seed-level Accuracy estimates; this dispersion is distinct from the between-subject standard deviations in Table~\ref{tab:overall}. For the reproduced entries shown in both tables, the means differ by at most 0.05 percentage points. The largest change in AdaRelate's four margins over V-IAG is 0.03 points. These repetitions retain the direction of the matched single-window comparisons.
\begin{table}[H]

\renewcommand{\thetable}{R1}
\renewcommand{\theHtable}{R1}
\caption{Three-seed baseline replication (mean$\pm$seed SD, \%). BrainTune's SEED entry is presented as a published reference in Table~\ref{tab:published}.}
\label{tab:baselineseeds}
\centering\small\setlength{\tabcolsep}{4pt}
\begin{tabular*}{\linewidth}{@{\extracolsep{\fill}}lcccc@{}}
\toprule
Method & SEED & MPED & SEED-IV & SEED-V \\
\midrule
DGCNN & 64.30$\pm$0.34 & 65.73$\pm$0.27 & 62.18$\pm$0.41 & 61.89$\pm$0.48 \\
EmT & 59.28$\pm$0.46 & 63.79$\pm$0.32 & 64.09$\pm$0.51 & 70.46$\pm$0.63 \\
HDGNet & 59.86$\pm$0.39 & 61.50$\pm$0.29 & 59.87$\pm$0.44 & 63.91$\pm$0.54 \\
MASA-TCN & 67.04$\pm$0.43 & 63.35$\pm$0.34 & 64.58$\pm$0.48 & 76.37$\pm$0.57 \\
PGCN & 62.40$\pm$0.51 & 63.22$\pm$0.37 & 61.40$\pm$0.56 & 64.84$\pm$0.65 \\
RGNN & 70.32$\pm$0.45 & 57.65$\pm$0.33 & 63.47$\pm$0.49 & 70.19$\pm$0.58 \\
BiHDM & 69.82$\pm$0.48 & 58.03$\pm$0.35 & 62.94$\pm$0.52 & 71.04$\pm$0.61 \\
BrainTune & --- & 60.33$\pm$0.59 & 41.90$\pm$0.93 & 34.75$\pm$1.08 \\
IAG & 70.99$\pm$0.54 & 58.92$\pm$0.41 & 64.82$\pm$0.59 & 71.94$\pm$0.68 \\
V-IAG & 71.23$\pm$0.56 & 59.00$\pm$0.43 & 65.16$\pm$0.61 & 72.09$\pm$0.70 \\
\bottomrule
\end{tabular*}
\end{table}
\addtocounter{table}{-1}
\endgroup
\section{Class-stratified adaptive channel-query analysis}
{The following maps and trajectory summaries retain the original diagnostic checkpoints. They describe the executed paths and are not regenerated from the updated aggregate result tables.}
\label{app:classmaps}

\begin{figure}[H]
  \centering
  \includegraphics[width=\linewidth,height=.78\textheight,keepaspectratio]{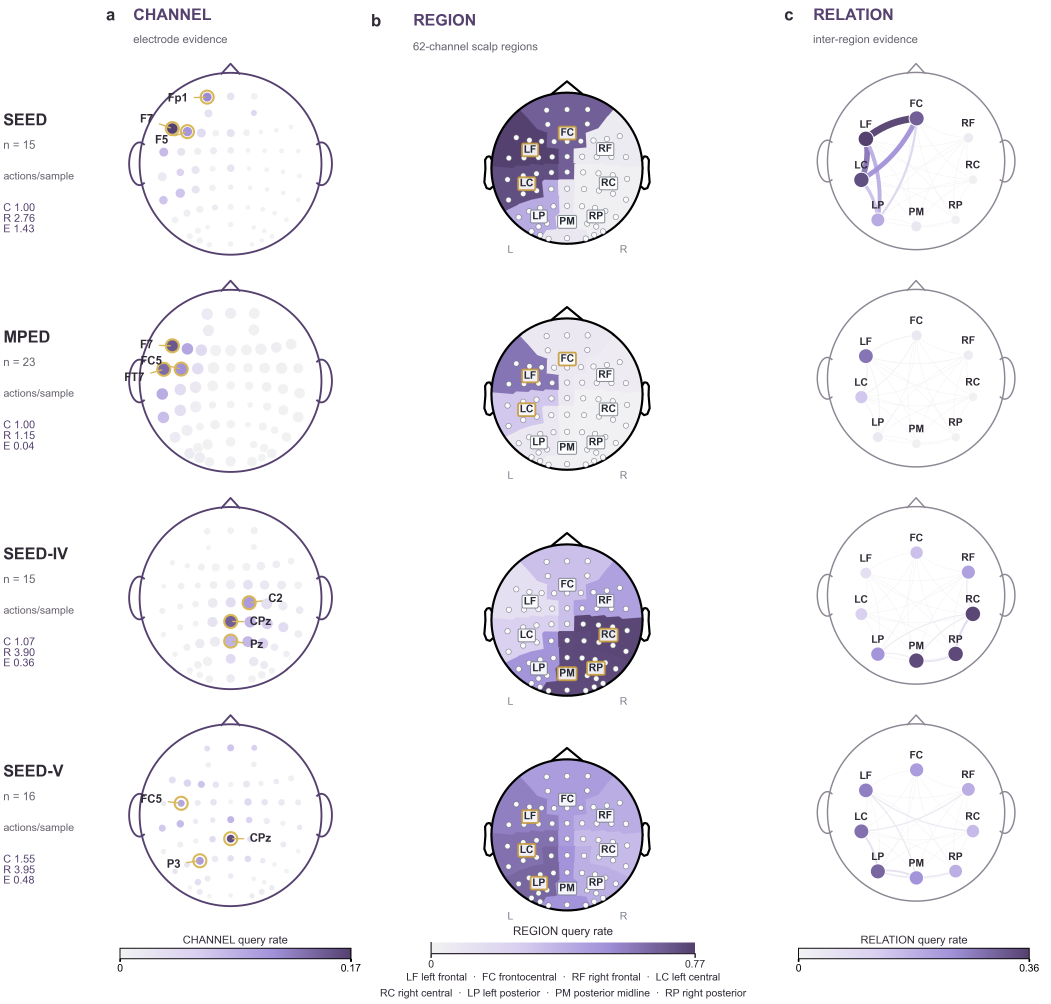}
  \caption{Four-dataset hierarchical evidence allocation. Each row contains a CHANNEL scalp map, an MNE scalp map of the eight sensor-defined REGION groups on the measured 62-channel montage, and a RELATION network. Colour gives target query rate, and row labels report mean CHANNEL/REGION/RELATION actions per sample. Channel maps display all 62 electrodes without interpolation; gold rings and adjacent labels identify the three largest mean rates. REGION shading is a sensor-space model allocation, not a source-localised cortical estimate.}
  \label{fig:appallocation}
\end{figure}

\begin{figure}[H]
  \centering
  \includegraphics[width=\linewidth,height=.78\textheight,keepaspectratio]{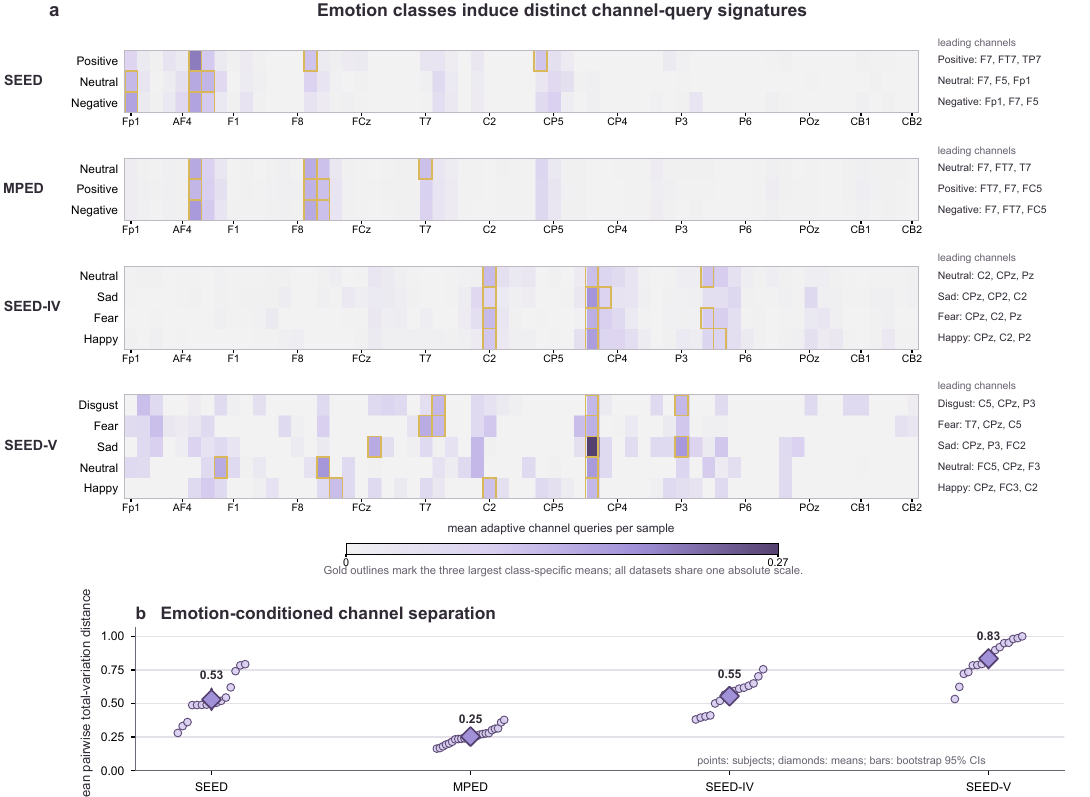}
  \caption{Emotion-conditioned channel-query signatures. (a) Subject-averaged true-class query rates on a common absolute scale; gold cells identify the three largest row means. (b) Subject-level mean pairwise total-variation distance between normalised class profiles. Diamonds and bars report means and bootstrap 95\% CIs.}
  \label{fig:appclasssignatures}
\end{figure}

The main paper concentrates on realised utility in a representative sensor-space view. Figure~\ref{fig:appallocation} supplies the complementary four-dataset execution-frequency view, resolving how often the frozen policy invokes CHANNEL, REGION, and RELATION targets. Figure~\ref{fig:appclasssignatures} then compares emotion-conditioned channel profiles. These behavioural summaries precede the complete class-wise topographies and typed-evidence maps below.

SEED follows the most relation-intensive paths, whereas MPED concentrates its shorter trajectory on REGION and CHANNEL decisions. SEED-IV and SEED-V allocate more actions to coarse regions before querying selected sensors. The common grammar therefore supports dataset-conditioned evidence depth without changing the legal action interface.

Mean pairwise total-variation distances are 0.53, 0.25, 0.55, and 0.83 for SEED, MPED, SEED-IV, and SEED-V. The router consequently retains reusable channel cores while increasing spatial differentiation when the emotion vocabulary and learned execution paths require it. The following full topographies preserve all 62 channels, use one absolute colour scale, and encode subject prevalence by marker area.

\subsection{SEED}

SEED retains a left frontal or frontotemporal concentration in all three classes, with class-dependent leading channels. The ringed sites are F7, FT7, and TP7 for Positive trials and Fp1, F7, and F5 for Neutral and Negative trials. The accompanying subject points show that top-ten concentration varies materially between participants even when the class mean is high.

\begin{figure}[H]
  \centering
  \includegraphics[width=\linewidth,height=.78\textheight,keepaspectratio]{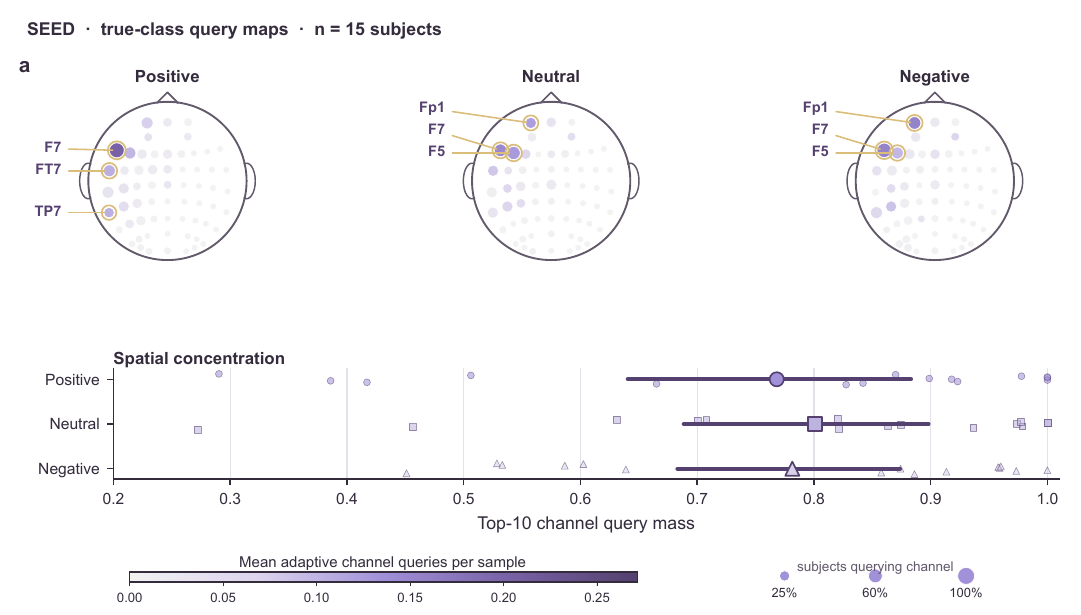}
  \caption{SEED true-class adaptive channel-query maps and subject-level spatial concentration. Colour gives mean channel queries per sample; marker area gives the fraction of subjects querying the channel. Gold rings and adjacent names identify the three largest class-specific means. Points in the lower panel are subjects; large markers and intervals are the subject mean and bootstrap 95\% CI of top-ten query mass.}
  \label{fig:classmapsseed}
\end{figure}

The ringed set changes between Positive and the other two classes, and the full 62-channel intensity field also changes. The trained classifier therefore uses distinct channel-query patterns across the true-class strata, demonstrating class-conditioned allocation within a shared policy.

\subsection{Three-class dataset}

MPED shows a consistent left frontotemporal region with class-dependent ordering. For Neutral, the ringed channels are F7, FT7, and T7; for Positive and Negative, they are F7, FC5, and FT7. The maps are derived after the four folds are merged within each subject, preserving $n=23$ as the independent unit. Larger markers indicate subject prevalence rather than additional window-level observations.

\begin{figure}[H]
  \centering
  \includegraphics[width=\linewidth,height=.78\textheight,keepaspectratio]{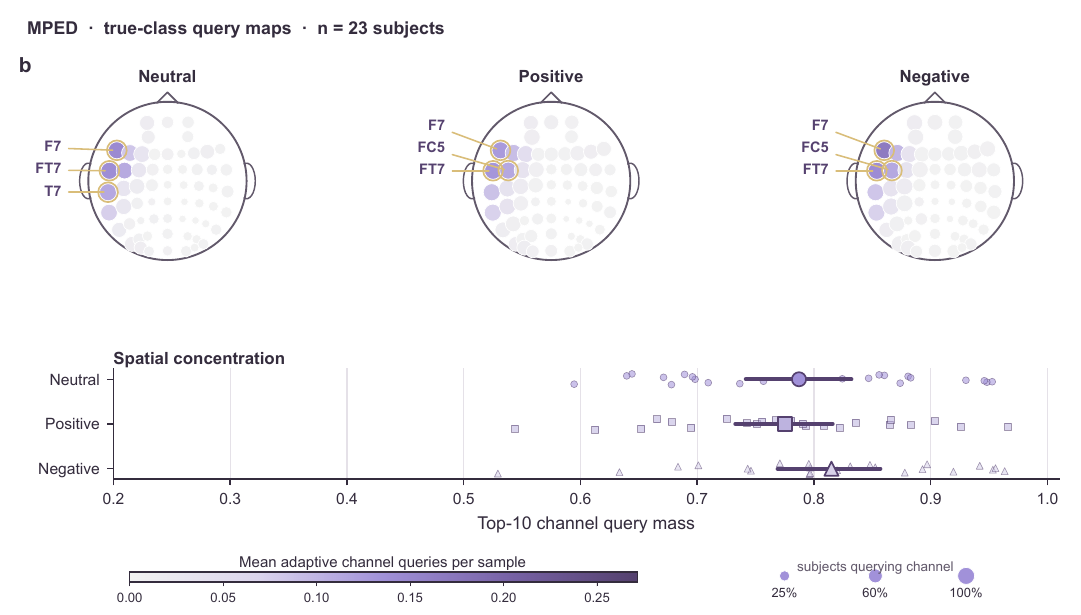}
  \caption{MPED true-class adaptive channel-query maps. The four outer folds are merged within participant before subject-level spatial summaries are formed. Channel names are placed beside every gold-ringed electrode with short leaders.}
  \label{fig:classmapsmped}
\end{figure}

The top-ten mass distributions are broad and include participants with weaker concentration than the class mean. This heterogeneity complements the 56.51\% exact-mask target-disagreement rate and distinguishes participant-specific paths from the class-average map. The map reports where the frozen router spends channel calls, whereas the matched control establishes whether sequential reinforcement learning improves Accuracy.

\subsection{SEED-IV}

SEED-IV moves the largest rates towards central and centroparietal sites. C2 and CPz appear in all four ringed sets; the third channel is Pz for Neutral and Fear, CP2 for Sad, and P2 for Happy. Shared central sites therefore coexist with class-specific ordering, revealing a stable computational core with class-conditioned allocation.

\begin{figure}[H]
  \centering
  \includegraphics[width=\linewidth,height=.78\textheight,keepaspectratio]{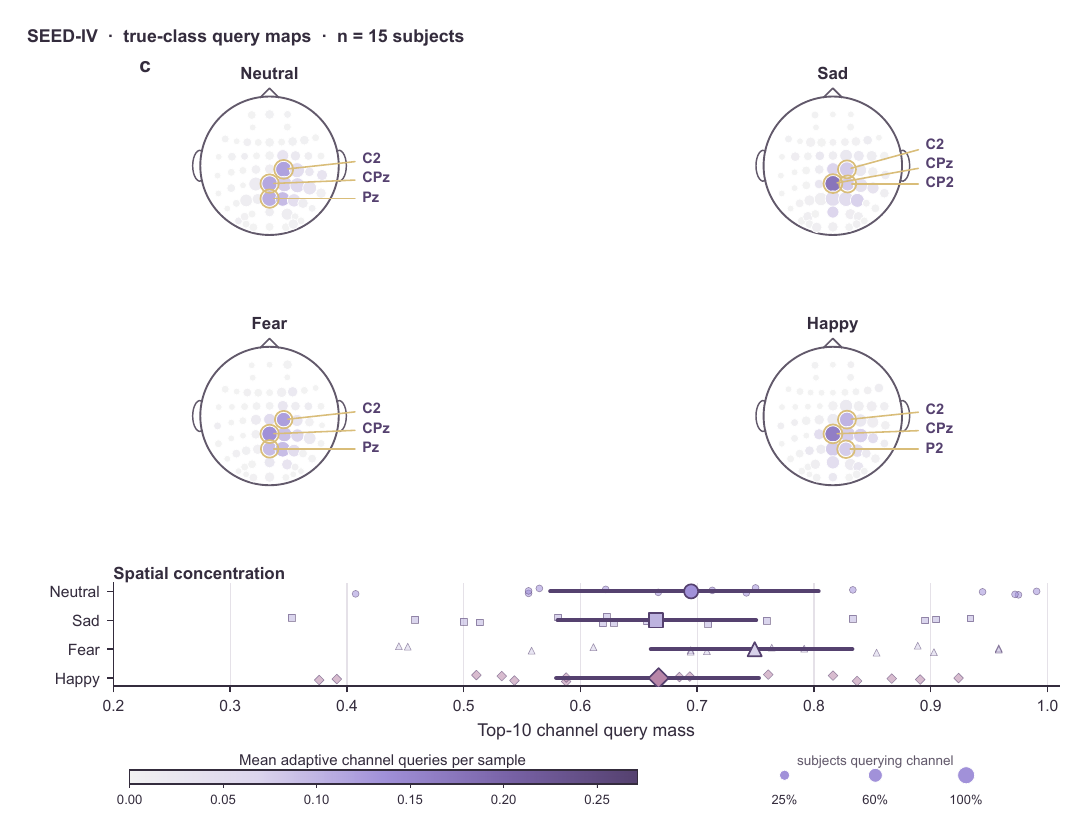}
  \caption{SEED-IV true-class adaptive channel-query maps and subject-level top-ten query mass. The four class maps occupy two rows at full single-column width. Direct channel labels replace a detached legend so the ringed sites can be read locally.}
  \label{fig:classmapsseediv}
\end{figure}

The subject distributions show overlapping concentration across the four classes. Together with the class-dependent ringed channels, this pattern shows that routing concentration and encoded evidence play complementary roles: the policy can reuse central candidates while changing their ordering and evidence content.

\subsection{SEED-V}

SEED-V produces the most diverse ringed sets. Disgust emphasises C5, P3, and CPz; Fear emphasises C5, T7, and CPz; Sad highlights FC2, P3, and CPz; Neutral highlights F3, FC5, and CPz; Happy highlights FC3, C2, and CPz. CPz is common, but its surrounding channels vary across emotion categories.

\begin{figure}[H]
  \centering
  \includegraphics[width=\linewidth,height=.78\textheight,keepaspectratio]{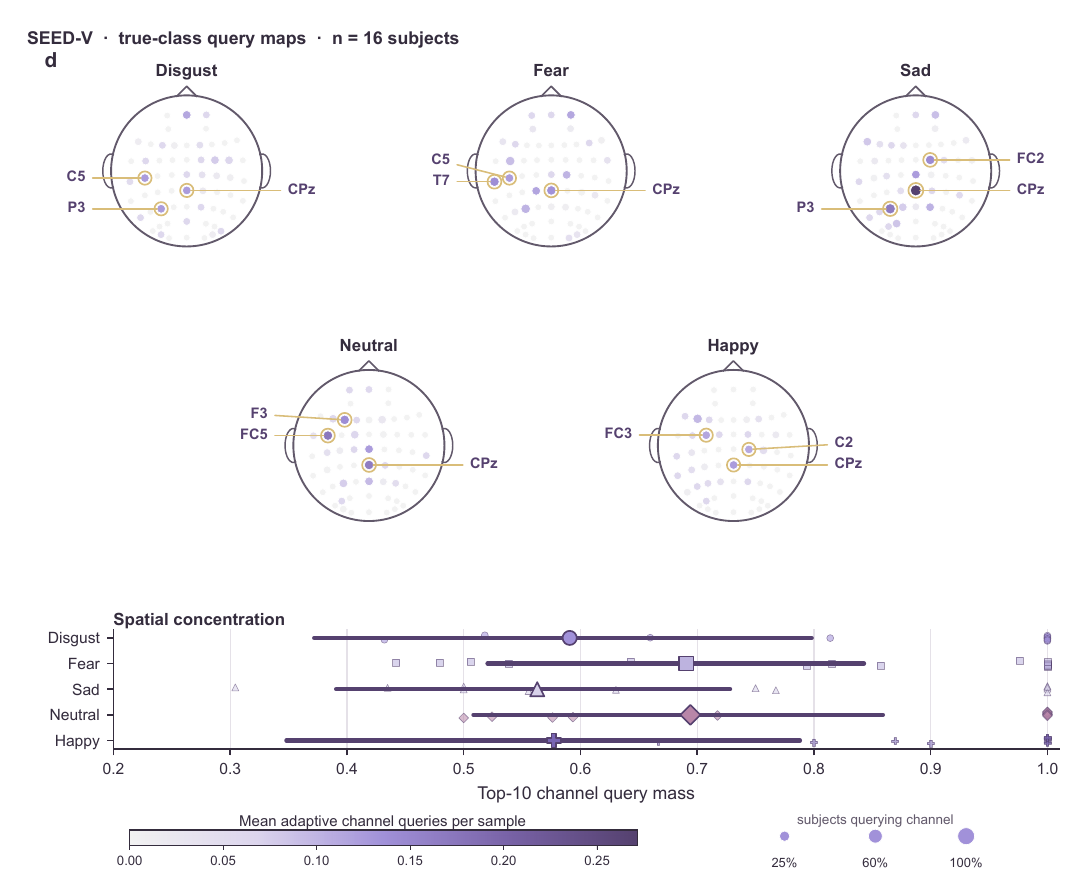}
  \caption{SEED-V true-class adaptive channel-query maps and subject-level spatial concentration. The five maps use two rows, followed by a full-width distribution panel. Colour and size retain the same absolute encodings as Figures~\ref{fig:classmapsseed}--\ref{fig:classmapsseediv}.}
  \label{fig:classmapsseedv}
\end{figure}

The five-class view makes the portability claim more precise. The same router interface accommodates a different emotion vocabulary and shifts its channel-use pattern, while the fitted prediction base remains dominant for this dataset. The maps demonstrate non-collapsed execution; the SEED-V Accuracy margin remains a property of the complete system.

\section{Path and mechanism audit}

\begin{figure}[H]
  \centering
  \includegraphics[width=\linewidth,height=.78\textheight,keepaspectratio]{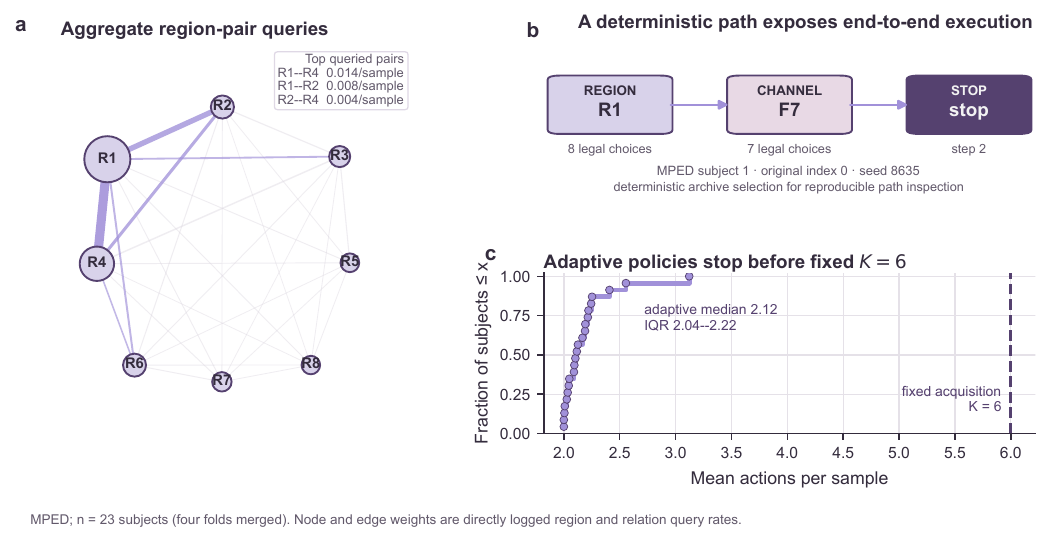}
  \caption{Mechanism audit. (a) Aggregate region-pair query network. (b) Deterministically selected sample path, REGION R1 $\rightarrow$ CHANNEL F7 $\rightarrow$ STOP. (c) Empirical cumulative distribution of subject-level adaptive actions per sample with exact $K=6$ as reference.}
  \label{fig:mechanism}
\end{figure}

On MPED, Figure~\ref{fig:mechanism} combines an aggregate region-pair network, a deterministic action path, and the adaptive-length distribution. The network aggregates region and relation query rates across 23 subjects. Anonymous nodes organise the typed computation graph, and edge thickness records the frequency with which the trained policy invokes each relation expert.

The centre panel shows the sample path selected by the smallest original index under the frozen rule: REGION R1, CHANNEL F7, then STOP. This deterministic example makes the action grammar and hard-call sequence concrete, while the final panel shows how subject-level adaptive path length departs from exact $K=6$.

\begin{table}[H]
\caption{Full action composition in the mechanism audit. Calls are averaged over 23 subjects after fold merging; STOP terminates a path and is excluded from evidence-call counts.}
\label{tab:actioncomposition}
\centering
\renewcommand{\arraystretch}{1.08}
\begin{tabular*}{\linewidth}{@{\extracolsep{\fill}}lcc@{}}
\toprule
Quantity & Mean per sample & Operational role \\
\midrule
REGION calls & 1.15 & opens geometry-region evidence \\
CHANNEL calls & 1.00 & invokes one selected channel expert \\
RELATION calls & 0.04 & invokes one legal region-pair expert \\
Total evidence actions & 2.19 & adaptive path length before termination \\
\bottomrule
\end{tabular*}
\end{table}

Table~\ref{tab:actioncomposition} shows that REGION and CHANNEL calls dominate, with few RELATION calls. Zeroing newly acquired evidence changes the next Full action in 1.45\% of eligible trajectories, compared with 0.00\% for one-shot top-$k$, and thus records feedback-sensitive replanning. Sample-conditioning extends across the path: even with an identical exact legal mask, 56.51\% of matched pairs choose a different target. The policy therefore adapts target identity to the sample state through both initial conditioning and acquired evidence.

\section{State-transition contribution and routing geometry}
\label{app:statetransitions}

\begin{figure}[H]
  \centering
  \includegraphics[width=\linewidth,height=.78\textheight,keepaspectratio]{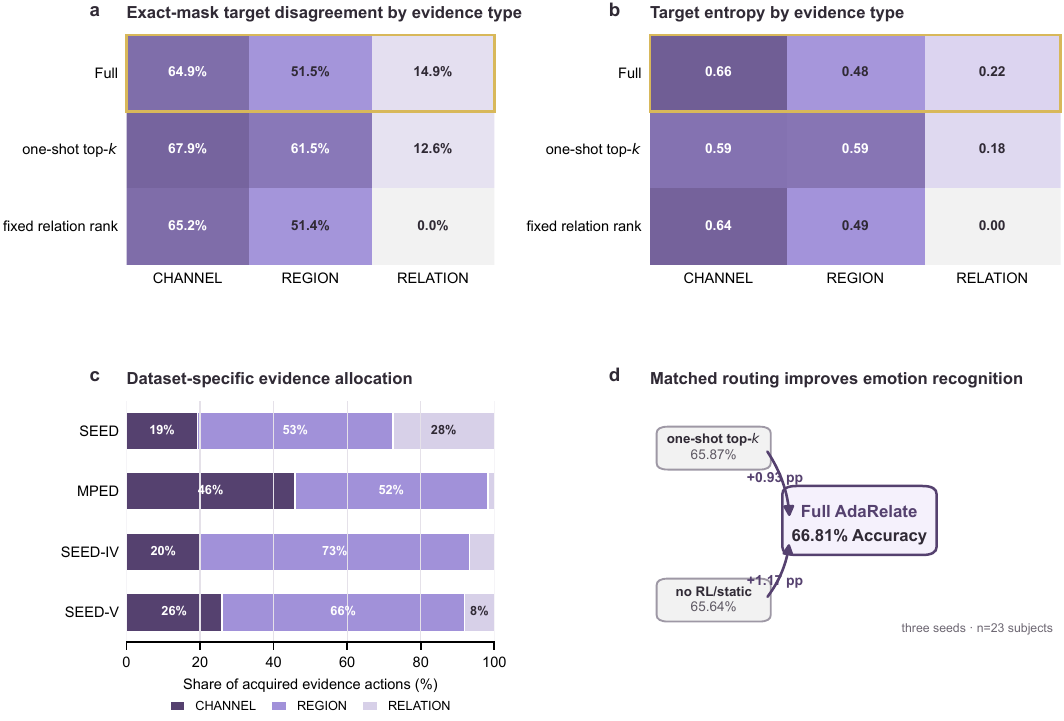}
  \caption{Typed state transitions and routing contribution. (a) Pairwise target disagreement under an exact legal-mask signature. (b) Normalised target entropy within CHANNEL, REGION, and RELATION decisions. Gold outlines identify Full \method{}. (c) Action-type shares on all four datasets. (d) Three-seed Accuracy and subject-paired Full-minus-control differences for the matched case.}
  \label{fig:statetransitions}
\end{figure}

Using MPED as the matched case, the three evidence states contribute at complementary levels. Figure~\ref{fig:statetransitions}a--b holds candidate availability fixed and measures whether target identity changes between samples sharing the same subject, fold, seed, step, action type, and exact legal-mask signature. Full \method{} yields target-disagreement rates of 64.90\%, 51.50\%, and 14.90\% for CHANNEL, REGION, and RELATION, with corresponding normalised target entropies of 0.66, 0.48, and 0.22. The result locates the strongest sample-conditioned variation in node and region selection while retaining non-zero relational variation.

Panel~c measures how often each state is entered. REGION accounts for 53\%, 52\%, 73\%, and 66\% of acquired evidence actions on SEED, MPED, SEED-IV, and SEED-V; the corresponding CHANNEL shares are 19\%, 46\%, 20\%, and 26\%. RELATION use is largest on SEED and more selective on the other datasets. These shifts quantify how one action grammar changes its computational scale with the recording distribution. Panel~d supplies the task criterion: Full \method{} improves Accuracy by $0.93\pp$ over one-shot top-$k$ and by $1.17\pp$ over no-RL/static routing. Target diversity and recognition contribution are therefore reported separately: panels~a--c resolve what changes along the path, while panel~d identifies the routing rule that performs better.

\begin{figure}[H]
  \centering
  \includegraphics[width=\linewidth,height=.78\textheight,keepaspectratio]{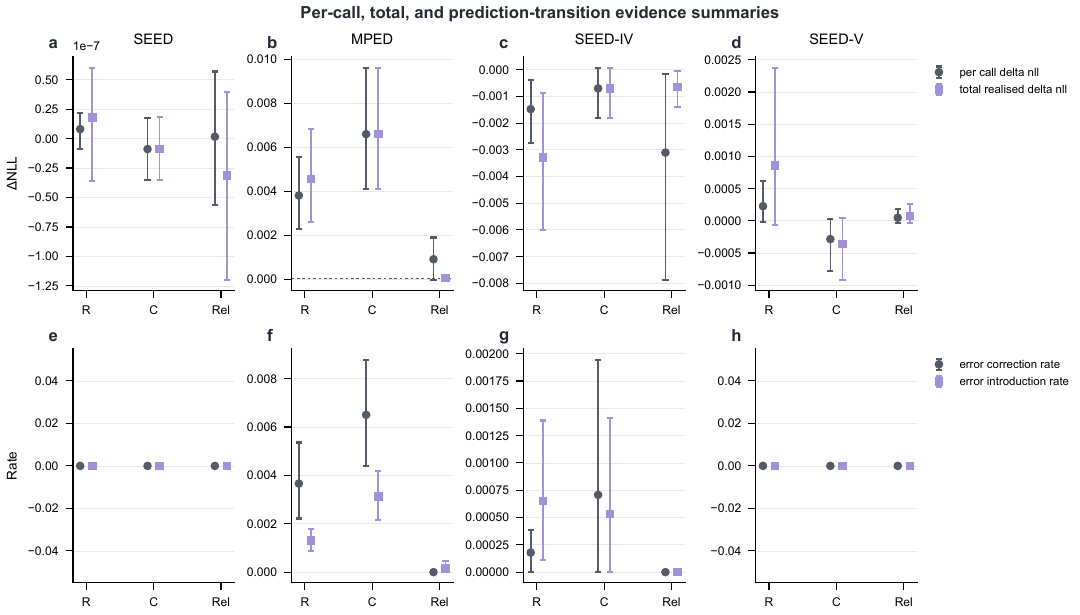}
  \caption{Complete evidence-utility and prediction-transition summaries. Panels~a--d report per-call and total realised $\Delta$NLL for REGION (R), CHANNEL (C), and RELATION (Rel). Panels~e--h report error-correction and error-introduction rates. Points are subject means and intervals are subject-bootstrap 95\% CIs.}
  \label{fig:fulltypeutility}
\end{figure}

Figure~\ref{fig:fulltypeutility} separates local evidence utility, total realised utility, and prediction-transition rates for every evidence type and dataset. The matched case exhibits the clearest positive REGION and CHANNEL effects. The remaining datasets place useful context around that result: the identical interface can preserve the anchor decision while adjusting confidence by different amounts and in different directions.

\begin{figure}[H]
  \centering
  \includegraphics[width=\linewidth,height=.78\textheight,keepaspectratio]{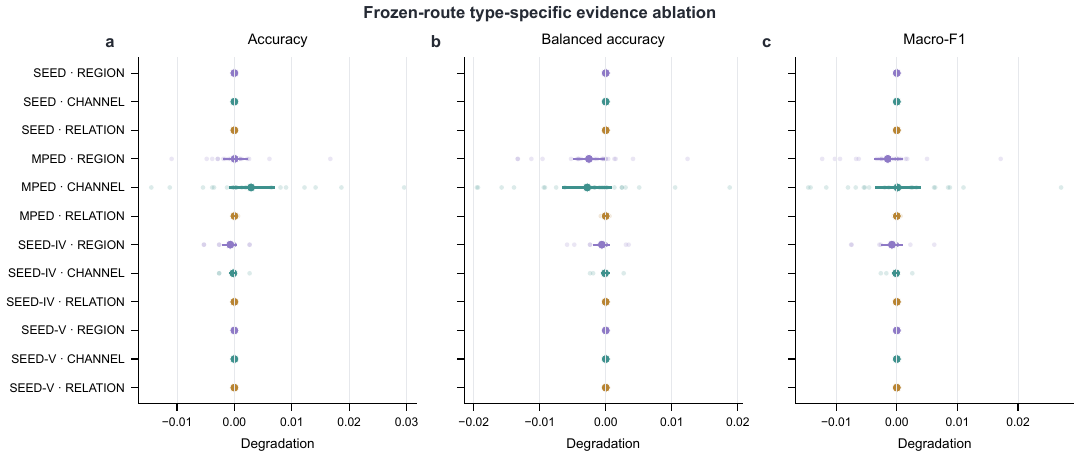}
  \caption{Frozen-route type-specific evidence ablation on all four datasets. Small points are subjects; large markers and intervals report the subject mean and bootstrap 95\% CI for Accuracy, balanced accuracy, and macro-F1 degradation after the selected evidence type is zeroed. Positive degradation denotes a reduction in performance.}
  \label{fig:fullablation}
\end{figure}

The frozen-route replay in Figure~\ref{fig:fullablation} holds every action identity, order, legality mask, and STOP decision fixed, then zeros one evidence type. This intervention tests the evidence carried by an executed path without changing the route itself. Probability-level effects most clearly resolve the matched-case REGION and CHANNEL contributions, including confidence refinements that preserve the final class label.

\begin{figure}[H]
  \centering
  \includegraphics[width=\linewidth,height=.78\textheight,keepaspectratio]{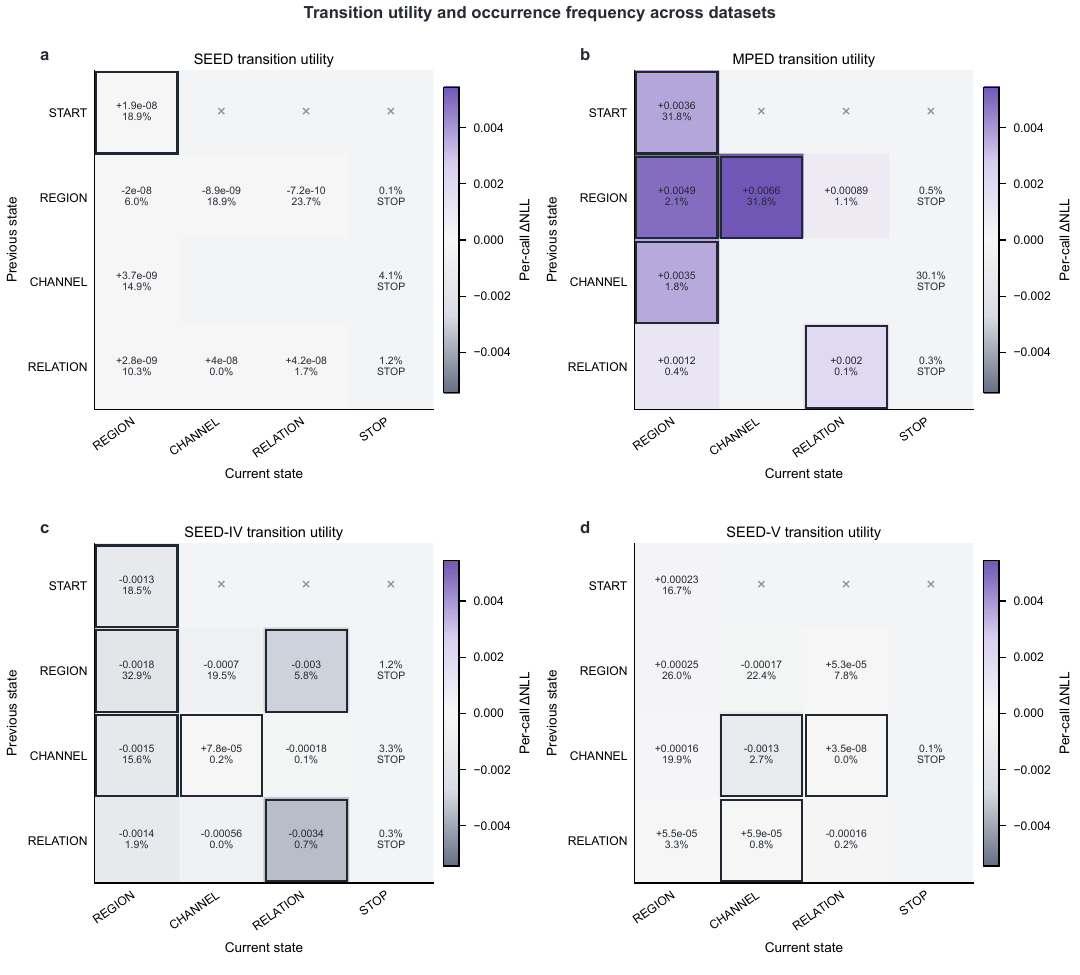}
  \caption{State-transition utility and occurrence frequency on all four datasets. Cell colour gives mean per-call $\Delta$NLL and text gives transition frequency. STOP cells report frequency only; $\times$ denotes a transition excluded by the typed action grammar. Outlined utility cells have 95\% CIs excluding zero.}
  \label{fig:fulltransitions}
\end{figure}

The transition matrices show how one legal grammar produces distinct execution regimes. The matched case concentrates on START$\rightarrow$REGION$\rightarrow$CHANNEL$\rightarrow$STOP, whereas the other datasets distribute more calls among repeated REGION states and selective RELATION transitions. The full view therefore links dataset-conditioned path geometry to the compact utility analysis in the main paper.

\end{document}